\documentclass{article}
\usepackage[preprint]{neurips_2025}

\usepackage[T1]{fontenc}
\usepackage[utf8]{inputenc}
\usepackage[hidelinks]{hyperref}
\usepackage{url}
\usepackage{enumitem}
\usepackage[small]{caption}
\usepackage{subcaption}
\usepackage[compact]{titlesec}
\titlespacing{\section}{0pt}{1ex}{0.5ex}
\titlespacing{\subsection}{0pt}{0.5ex}{0ex}
\titlespacing{\subsubsection}{0pt}{0.5ex}{0ex}
\usepackage{amsmath,amssymb,amsfonts}
\usepackage{amsthm}
\allowdisplaybreaks
\usepackage[table]{xcolor}
\usepackage{booktabs,tabularx,array}
\usepackage{graphicx}
\usepackage{pgfplots}
\pgfplotsset{compat=1.17}
\usepackage{xspace}
\usepackage{fontawesome5}
\usepackage{listings}
\usepackage[noabbrev,capitalize]{cleveref}
\newtheorem{theorem}{Theorem}
\providecommand{\Description}[1]{}  
\crefname{lstlisting}{listing}{listings}
\Crefname{lstlisting}{Listing}{Listings}

\newcommand{\best}[1]{\cellcolor{green!10}\textbf{#1}}
\newcommand{\model}{Instinct-Reranker\xspace}  
\newcommand{\codefont}{\fontfamily{lmtt}\selectfont}
\usepackage{pifont}
\definecolor{reqcolor}{RGB}{31,94,168}
\usepackage{tikz}
\newcommand{\reqbadge}[1]{\tikz[baseline=(b.base)]\node[circle,fill=reqcolor,
  text=white,inner sep=0pt,minimum size=1.3em,
  font=\sffamily\bfseries\fontsize{6.5}{7}\selectfont](b){#1};}
\DeclareRobustCommand{\rone}{\reqbadge{R1}\xspace}
\DeclareRobustCommand{\rtwo}{\reqbadge{R2}\xspace}
\DeclareRobustCommand{\rthree}{\reqbadge{R3}\xspace}
\DeclareRobustCommand{\circleone}{\ding{192}}
\DeclareRobustCommand{\circletwo}{\ding{193}}
\usepackage{wrapfig}
\newcommand{\seesawfig}[1]{\begin{wrapfigure}{r}{0.5\textwidth}
  \vspace{-1.2em}\centering\includegraphics[width=\linewidth]{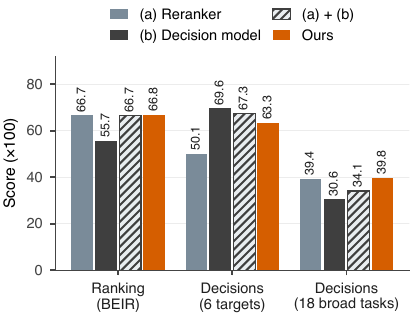}
  \vspace{-1.6em}\caption{#1}\label{fig:seesaw}\vspace{-0.8em}\end{wrapfigure}}

\newcommand{\filepath}[1]{\path{#1}}
\lstdefinestyle{artifact}{
  basicstyle={\codefont\footnotesize},
  xleftmargin=6pt,
  xrightmargin=6pt,
  frame=tb,
  tabsize=2,
  showstringspaces=false,
  breaklines=true,
  breakatwhitespace=false,
  columns=fullflexible,
  keepspaces=true,
  captionpos=b,
  backgroundcolor=\color{blue!4},
  aboveskip=0.8\baselineskip,
  belowskip=0.2\baselineskip
}
\newcommand\myshade{85}
\colorlet{myurlcolor}{blue}
\hypersetup{
  citecolor  = black,
  urlcolor   = myurlcolor!\myshade!black,
  colorlinks = true,
}

\title{\model:\\ From Ranking to Decisions in Retrieval}
\author{%
  Siqiao Xue\thanks{Correspondence: \texttt{siqiao\_xue@163.com}}\quad
  Zexian Zhang\quad
  Ning Hu\\[0.4em]
  \href{https://zoowork.ai/}{\textcolor{blue!60!black}{ZooWork.ai}}\\[0.6em]
  \textbf{%
    \href{https://huggingface.co/collections/srpone/zoowork-instinct-reranker-6afa7412c0f1dc548bbf02be}%
      {\textcolor{blue!60!black}{%
        \raisebox{-0.22ex}{\includegraphics[height=1em]{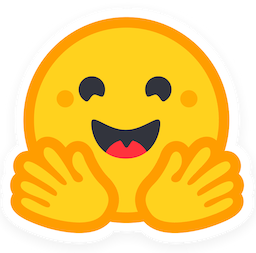}}%
        \enspace Models}}%
    \quad
    \href{https://github.com/SerendipityOneInc/instinct-reranker}%
      {\textcolor{blue!60!black}{\faGithub\enspace{Code}}}%
  }%
}
\date{}

\newcommand{\sftlossequation}{\begin{equation}
  \mathcal{L}_{\mathrm{SFT}}=
  \tfrac{1}{2}\underbrace{\frac{1}{|G|}\sum_{i\in G}\mathrm{BCE}(\sigma(s_i),y_i)}_{\text{level}}
  \underbrace{-\log\frac{e^{s_g}}{\sum_{i\in G}e^{s_i}}
  +\frac{1}{|\mathcal{P}|}\sum_{(i,j)\in\mathcal{P}}\log(1+e^{s_j-s_i})}_{\text{shape}},
  \label{eq:sft_loss}
\end{equation}}

\newcommand{\mainlimitations}{}
\newcommand{\appendixlimitations}{\section{Limitations}\label{app:limitations}\limitationstext}

\newcommand{\priorshiftequation}{\begin{equation}
  \operatorname{logit}P_t(y=1\mid x)=s(x)+\operatorname{logit}\pi_t-\operatorname{logit}\pi_{\mathrm{train}},
  \label{eq:prior_shift}
\end{equation}}
\newcommand{\rllossequation}{\begin{equation}
  \mathcal{L}_{\mathrm{RL}}=-\frac{1}{M}\sum_{g}\hat A_g\sum_{i\in E}\log\mathrm{Bern}(a_{gi};p_i)
  +\lambda_{\mathrm{KL}}\,\overline{\mathrm{KL}}\bigl(p\,\Vert\,p^{\mathrm{ref}}\bigr)
  +\lambda_{\mathrm{B}}\,\overline{(p-y)^2}.
  \label{eq:rl_loss}
\end{equation}}

\begin{document}
\maketitle
\begin{abstract}
Retrieval systems and agents use reranker scores not only to order
candidates but as decisions: which documents to keep, and whether any is
relevant. Current models trade one use for the other: rerankers order
well but decide poorly at one threshold, and a dedicated decision model
decides well but ranks worse. \model (0.8B, 2B, and 4B) judges each
candidate on its own under a task instruction and returns
$P(\text{yes})$ in one forward pass, trained so that its score level
stays stable across retrains. As rankers, our models match or outperform
open rerankers of their size on most of nine benchmark families. As decision models, our 4B model outperforms open rerankers on six judged decision targets, and matches
or outperforms frontier decision models on tasks such as answer
triggering, budget constraints, and, in a post hoc analysis, decisions
across broad retrieval tasks, without giving up ranking. We release all three models on
Hugging Face.
\end{abstract}
\vspace{0.5em}
\noindent\begin{minipage}{\textwidth}
\centering
\includegraphics[width=\textwidth]{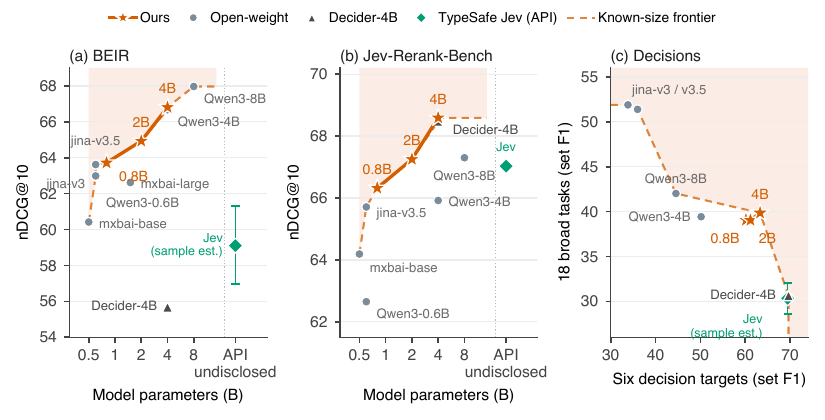}
\Description{Three scatter panels: BEIR nDCG@10 and Jev-Rerank-Bench nDCG@10 against model size, with API models in a separate column, and set F1 at one threshold on six decision targets against 18 broad tasks; dashed frontiers over known-size models.}
\captionof{figure}{Ranking against model size (a, b) and decisions (c); dashed:
frontier over known-size models; API models (size undisclosed) sit apart. (a)~BEIR nDCG@10.
(b)~Jev-Rerank-Bench nDCG@10, one call per candidate (\Cref{tab:jevb}).
(c)~Set F1 at each model's one threshold on the six decision targets and
on 18 broad tasks, shown separately (\Cref{sec:exp_breadth}); the frontier joins
models that no other known-size model beats on both, and models that our
0.8B beats on both are omitted. Bars: 95\% intervals of Jev's sampled
estimates.}
\label{fig:intro_frontier}
\end{minipage}
\vspace{0.5em}

\section{Introduction}
\label{sec:introduction}
Rerankers are usually evaluated by how well they order candidates.
In retrieval-augmented systems and agents,
\textbf{the scores also become decisions}: which candidates to
keep, whether any is good enough, or whether to search again instead of
answering from irrelevant context. A wrong decision feeds an irrelevant
document into the answer or hides the evidence, and ranking metrics, which
see only the order, do not record it. Relevant candidates vary in number by
query, so a fixed top-$k$ admits irrelevant or drops relevant
ones. We study independent acceptance decisions at one threshold.

Current rerankers fit this need only in part. They are trained and selected by
ranking metrics, which depend on the scores only through the order within
each query (\Cref{sec:background}). Two rerankers with the same nDCG can
therefore need a different threshold on every task. Joint scoring can also make a candidate's score depend on the other
candidates in the pool. Reasoning rerankers \citep{rank1} generate a rationale before each judgement;
this helps on hard queries but multiplies the cost of a call that an agent
makes at every step, and the rationale does not by itself fix the score
level.

\seesawfig{Ranking and decisions at 4B. (a)~Qwen3-Reranker-4B;
(b)~Decider-4B; (a)+(b): the top candidates of (a), as many as (b)
accepts (\Cref{app:pipelines}).}
\paragraph{Why be good at both ranking and decisions?} Agents need
both, and one model that does both helps in two ways.
\circleone~\emph{Quality.} Current models sit on a seesaw: they gain one
ability by giving up the other (\Cref{fig:seesaw}). (a)~A reranker ranks
well but decides poorly at one threshold. (b)~A decision model
such as Perplexity's Decider Flash v1.3 \citep{pplxdecider} (Decider-4B
below) decides well on the tasks it targets but ranks lower on most
benchmark families (\Cref{tab:main_results}), and its
threshold does not carry over to other retrieval tasks. Our 4B model
ranks as well as the reranker, decides nearly as well as the decision
model on its targets, and, in a post hoc analysis, its one threshold holds up across broad
retrieval tasks about as well as the reranker's.
\circletwo~\emph{Deployment.} Pairing (a) with (b) doubles the forward
passes and, with both models loaded, the GPU memory, and gives a ranking and a selection that
often disagree, which the agent must reconcile; even reconciled, the
pair selects worse sets than ours on broad tasks. A single model that does both serves
them with one forward pass and one threshold, and the candidates it
accepts are always the top of its own ranking.

We study a \emph{System One} decision model: one fast yes/no judgement
per candidate, leaving slower reasoning to a separate model when needed
\citep{kahneman,typedbench}. A task instruction defines relevance---answer,
refute, solve, or satisfy a constraint---and the model returns
$P(\text{yes})$ without generating a rationale. For independent selection, we seek scores that are
\emph{isolated} from other candidates, \emph{anchored} in level by
training, and \emph{graded} by relevance targets. We test the trade-off between level and shape losses.

We train 0.8B, 2B, and 4B models on local teacher judgements, rules,
and source annotations, adding data one family at a time.
\Cref{fig:intro_frontier} compares
the released models with open and API rerankers and a decision model on ranking and decisions. Our contributions are:
\begin{itemize}[leftmargin=*,itemsep=1pt,topsep=2pt]
\item We frame reranking as decisions. Agents act on reranker
  scores as decisions, yet current models sit on a seesaw
  (\Cref{fig:seesaw}): rerankers rank well but decide poorly at one
  threshold, decision models decide well on their targets but rank lower on
  most benchmarks, and pairing the two doubles the inference cost. We state three
  requirements for one model to do both and a protocol that tests them: served, matched, and gated
  thresholds on six decision targets, transfer of one threshold to tasks
  outside them, and insertion and budget tests
  (\Cref{sec:background,sec:exp_agentic}). Our objective, a level term added to ranking losses, keeps a
  reranker's ranking quality while fixing its threshold across retrains
  (\Cref{sec:decision_ready,sec:exp_ablation}).
\item We release \model, 0.8B, 2B, and 4B decision rerankers trained on
  data curated one family at a time (\Cref{app:curation}). They match or
  outperform open single-pass rerankers of their size on most of nine benchmark
  families (\Cref{sec:exp_ranking}).
\item We show that on six decision targets, one shipped threshold selects better candidate sets
  than open rerankers' fitted thresholds, mainly by rejecting lists with
  no answer; against a dedicated decision model, our 4B model is level or
  better on several decision measures and trails on its targets, while ranking far
  higher; inserted
  documents leave existing decisions almost unchanged (\Cref{sec:exp_agentic}).
\end{itemize}

\paragraph{Related work and what is new.}
Pointwise yes/no reranking already provides independent scores
\citep{monot5,qwen3}. Ranking losses leave the score level free; adding a
pointwise term constrains it during training, and calibrated ranking
objectives refine this combination for learning-to-rank models
\citep{sculley2010,yan2022scale,bai2023regression}. Score calibration and
list truncation offer other ways to turn scores into decisions
\citep{platt1999,explainrank,arampatzis2009,choppy}, and SetR selects
complementary evidence jointly for multi-hop questions
\citep{setr2025} (\Cref{app:related}). Our loss follows the
calibrated-ranking line; what is new is the question and the evidence: can
one compact LLM reranker also serve as the decision model? We state what this requires, separate what each loss term
adds to ranking, selection, and stability across retrains, and test
one shipped threshold against open rerankers and a dedicated decision
model.

\section{Background and problem formulation}
\label{sec:background}

\subsection{Rerankers}
\label{sec:bg_formulation}
Given a task instruction $u$, a query $q$, and candidates
$D_q=\{d_1,\ldots,d_n\}$, a \emph{reranker} scores each candidate,
$f(u,q,d)\in\mathbb{R}$, so that sorting by $f$ puts relevant candidates
first. Language-model
rerankers take two main forms (\Cref{tab:readouts}). A
\textbf{pointwise} reranker reads one candidate at a time and answers
whether it is relevant; with prompt $x$ and yes/no answer tokens $\mathcal{Y}$ and $\mathcal{N}$, its score is
\begin{equation}
  P_\theta(\text{yes}\mid u,q,d)=
  \frac{\sum_{t\in\mathcal{Y}}P_\theta(t\mid x)}
       {\sum_{t\in\mathcal{Y}\cup\mathcal{N}}P_\theta(t\mid x)},
  \label{eq:pyes}
\end{equation}
as in monoT5 \citep{monot5} and Qwen3-Reranker \citep{qwen3}. A \textbf{listwise} reranker reads a window
of $m$ candidates and outputs an order, or a distribution over them,
$\pi_\theta(j\mid u,q,W)\propto\exp(z_j)$ (RankGPT
\citep{rankgpt}, FIRST \citep{first}, jina-reranker-v3 \citep{jina3}).
Listwise models compare candidates directly, but their scores are
relative to the window, unlike independent pointwise scores.

\subsection{Task 1: classical reranking}
\label{sec:task_classic}
Classical reranking orders $D_q$ and evaluates that order against graded
relevance, for example with nDCG@10 (\Cref{app:metrics}). Any strictly
increasing transformation $g_q$, even one chosen separately for each
query, preserves this metric:
\begin{equation}
  \mathrm{nDCG@}k(g_q\circ f;q)=\mathrm{nDCG@}k(f;q)
  \qquad \forall q.
  \label{eq:invariance}
\end{equation}
The level of the scores is therefore free: classical reranking neither
asks for nor rewards a score that means the same thing on every query.

\subsection{Task 2: reranking as decisions}
\label{sec:bg_challenge}
In retrieval-augmented systems and agents, no reader scans the ranked
list; the agent acts on the scores \citep{react,searchr1,selfrag,crag}.
Each score becomes a decision: whether the candidate enters the context,
whether any candidate is good enough, and whether to search again instead
of answering from irrelevant context, which can hurt the answer
\citep{shi2023distracted,yoran2024robust}. We therefore evaluate the
reranker as a decision component: which documents to accept, and whether
to accept any.

\begin{figure*}[t]
\centering
\includegraphics[width=\textwidth]{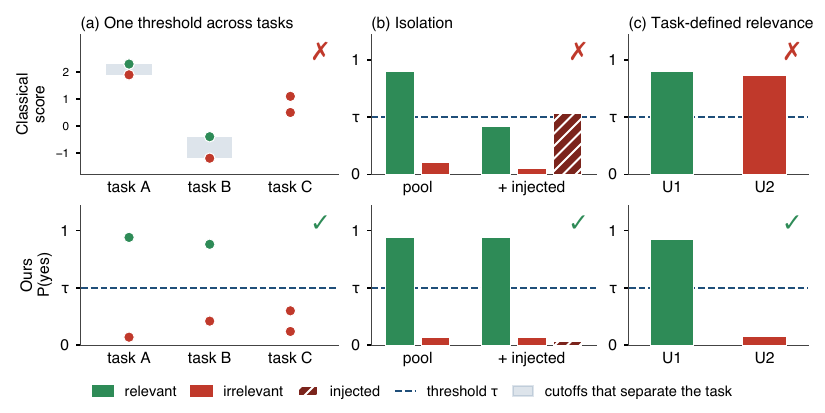}
\Description{Toy illustration of three requirements, classical reranker on top and ours below: task-dependent score levels with different cutoffs, an inserted candidate pushing an honest one below the threshold, and a score that ignores a changed instruction.}
\caption{Three requirements illustrated with toy scores. (a)~Task-dependent
score levels need different cutoffs. (b)~Joint scoring lets an inserted
candidate push an honest one below $\tau$. (c)~A topical score ignores
the changed instruction. Top: classical reranker; bottom: ours.}
\label{fig:requirements}
\end{figure*}

Relevance is defined by a task instruction $u$
(answer the query, refute the claim, solve the problem, satisfy the
constraint). With $r(u,q,d)\in\{0,1\}$ the judgement of whether $d$
satisfies $u$, the relevant candidates $R_q=\{d\in D_q: r(u,q,d)=1\}$ may
be empty. The accepted set is
\begin{equation}
  A_\tau(u,q)=\{d\in D_q: f(u,q,d)\geq\tau\},
  \label{eq:decision_set}
\end{equation}
judged by how well it matches $R_q$ (set $\mathrm{F}_1$;
\Cref{app:metrics_decision}); returning nothing is correct exactly when
nothing relevant exists, as in question answering with unanswerable
questions \citep{rajpurkar2018squad2} and answer triggering
\citep{wikiqa,selqa}. A fixed positive $k$ cannot return an empty set and may keep too many or
too few documents; query-dependent truncation addresses this problem
\citep{arampatzis2009,choppy}. We study three properties for using
pointwise scores as decisions (\Cref{fig:requirements}).

\noindent\rone \emph{One threshold across tasks.} The agent
  cannot tune $\tau$ for every task it meets. If the scores are calibrated
  within each task $t$,
  \begin{equation}
    \Pr(r=1\mid f=p,\,t)=p \quad \forall p,t,
    \label{eq:calibration}
  \end{equation}
  then the fixed costs $c_{\mathrm{A}}$ for false acceptance and
  $c_{\mathrm{R}}$ for false rejection yield the shared optimum:
  \begin{equation}
    \tau^\star=\frac{c_{\mathrm{A}}}{c_{\mathrm{A}}+c_{\mathrm{R}}}.
    \label{eq:bayes_threshold}
  \end{equation}
  Agents already gate retrieval on such scores \citep{crag,adaptiverag},
  but classical rerankers are poorly calibrated, with a
  different score level on each task \citep{penha2021calibration,yan2022scale},
  so no cutoff fits all (\Cref{fig:requirements}a).

\noindent\rtwo \emph{Isolation.} A candidate's decision should not change
when other candidates enter the pool. Retrieved documents can contain
injected instructions \citep{greshake2023injection,inj_rankers}.
Joint scoring couples candidates through shared context, so an inserted
document can change honest candidates' scores or push them below
$\tau$ (\Cref{fig:requirements}b).

\noindent\rthree \emph{Task-defined relevance.} The score must
  follow the instruction $u$, not topical overlap alone: the same candidate
  can be relevant under one instruction and irrelevant under another.
  Retrieval models are only beginning to be evaluated and trained for this
  \citep{tart,followir,promptriever} and still fail when relevance turns on
  negation or on reasoning \citep{nevir,bright}; a reranker trained on
  topical relevance scores a passage alike under different instructions
  (\Cref{fig:requirements}c).

Ranking quality alone guarantees none of these properties: a query-wise
score shift preserves nDCG but changes the accepted set, joint scoring
can couple candidates, and relevance may depend on the instruction.
We call a reranker evaluated for both ordering and selection a
\emph{decision reranker}.

\section{A decision model for reranking}
\label{sec:method}

\subsection{Architecture, inputs, and outputs}
\label{sec:pointwise}
We adapt Qwen3.5 base models (0.8B, 2B, 4B) with LoRA \citep{lora}.
Each prompt $x(u,q,d)$ contains an instruction, query, and one candidate
(truncated to 2,048 tokens; prompt in \Cref{app:prompt}). One forward pass returns
$P_\theta(\text{yes}\mid u,q,d)$ (\cref{eq:pyes}), with no
rationale. Candidates are scored independently in parallel, then
sorted or accepted at the shipped threshold $\tau=0.5$.

\subsection{Decision-ready scoring}
\label{sec:decision_ready}
Our design targets \rone{} with the objective, \rtwo{} with
the readout, and \rthree{} with the inputs and data.
\Cref{tab:readouts} compares the rerankers on these axes.

\paragraph{\texorpdfstring{\rone}{R1}{} An anchored objective.} Training fixes the score level on its mixture;
cross-task calibration needs further assumptions. We call a score \emph{anchored} when the objective has a unique minimizer along
the direction shifting all scores of a query by one constant
(unless a group's targets are all 0 or 1), a property of the loss,
not of the trained model. Our
objective is $\mathcal{L}=\alpha\,\mathcal{L}_{\mathrm{level}}+
\beta\,\mathcal{L}_{\mathrm{shape}}$ (\Cref{eq:sft_loss}). This is the
standard multi-objective form of calibrated ranking
\citep{yan2022scale,bai2023regression} with an added pairwise term, so our
ablation tests that form against each of its parts
(\Cref{sec:exp_ablation}). The shape
terms, a within-query group cross-entropy and a pairwise term, order
candidates but ignore that shift; only soft-target binary cross-entropy
anchors the level (\Cref{app:anchoring}). Contrastive or listwise losses, or $\alpha=0$, leave the level unidentified
\citep{yan2022scale,explainrank}.

The level term learns expected soft relevance targets, rather than
automatically estimating a binary relevance probability. When these are
proportional to gains, their ordering maximizes expected DCG \citep{cossock2008}. The shape terms sharpen
individual scores and make the objective improper
\citep{bai2023regression,sculley2010}, so we keep both and test the
trade-off: the level term stabilizes the score level across retrains, and the
shape terms carry the ranking at a small cost in selection
(\Cref{sec:exp_ablation}). Threshold transfer is a separate question, addressed below.

\paragraph{\texorpdfstring{\rtwo}{R2}{} An isolated readout.} The model scores
one candidate per forward pass (\Cref{sec:pointwise}), so the score is
\emph{isolated}, $f(u,q,d;D_q)=f(u,q,d)$, by construction. Every decision
set is then a top-$k$ prefix of one ranking, and an inserted candidate can
change only its own decision, unlike window-normalized scores (\Cref{app:window}).

\paragraph{\texorpdfstring{\rthree}{R3}{} Instructions in the input and the data.} The
instruction $u$ is part of every prompt and every training record, so the
score can depend on $u$ as well as on $(q,d)$. The training mixture
spans families whose instructions define relevance differently (answer a
question, find a counter-argument, retrieve code solving a problem;
\Cref{app:curation}), supervising task-dependent scores. FollowIR,
NevIR, and the workflow tasks of \Cref{sec:exp_agentic} test this.

\paragraph{Thresholds under prior shift.} Anchoring fixes the score level
on the training mixture. We analyze a restricted transfer: the input
distribution within the relevant class and within the irrelevant class
each stays unchanged; only their proportions change. This label-shift
assumption does not cover arbitrary changes of task or relevance criterion.

\begin{theorem}[Thresholds under prior shift]
\label{thm:prior_shift}
Let a task $t$ and the training mixture have positive rates
$\pi_t,\pi_{\mathrm{train}}\in(0,1)$ and equal class-conditionals,
$p_t(x\mid y)=p_{\mathrm{train}}(x\mid y)$.
Assume finite $s(x)$ with $\sigma(s(x))=P_{\mathrm{train}}(y=1\mid x)$
a.s. Then
\priorshiftequation
and, for fixed costs $c_{\mathrm{A}},c_{\mathrm{R}}>0$, the Bayes rule
accepts when $s(x)\geq\operatorname{logit}\tau^\star-
\operatorname{logit}\pi_t+\operatorname{logit}\pi_{\mathrm{train}}$,
where $\tau^\star=c_{\mathrm{A}}/(c_{\mathrm{A}}+c_{\mathrm{R}})$.
This cutoff has slope $-1$ in $\operatorname{logit}\pi_t$.
A score calibrated within every task instead admits the same cost-optimal
cutoff $\tau^\star$ among score-based rules.
\end{theorem}

This is the Bayes correction for label shift \citep{saerens2002};
\Cref{app:proof_prior_shift} gives the proof. We use its slope as a
diagnostic reference for task-dependent thresholds
(\Cref{sec:exp_transfer}).

\subsection{Training}
\label{sec:training}
Training has two stages. Stage-1, supervised distillation of relevance
judgements with LoRA (rank 32, scaling 64) on all linear layers, produces
the released models. Stage-2 is an optional reinforcement-learning (RL) step on
decisions: it helps when a deployment fixes a threshold for one task, but it
is not uniformly better, since most of its gain is a shift in score level
that recalibration also achieves, at some cost to ranking
(\Cref{sec:exp_rl}). We therefore keep it as a task-specific option rather
than part of the general recipe.

\paragraph{Data curation.} Each training record is a query with its task
instruction and candidates with soft targets $y\in[0,1]$: derived from local teacher judgements and source annotations,
with annotated positives kept at 0.95 or above
(\Cref{app:train_sources}). Training queries are screened against every
evaluation set (\Cref{app:decontamination}). The mixture grows one family
at a time: changes are predeclared, trained across seeds, and adopted
only if that family improves without harming others (\Cref{app:curation}).

\paragraph{Stage-1: supervised training.} Each step samples a query and a
group $G$ of 16 of its candidates: one positive (gold, else target at least
0.5), the non-positive with the highest target, and the rest at random. With margins $s_i=\operatorname{logit}P_\theta(\text{yes}\mid
u,q,d_i)$ and the positive $g$, the loss is
\sftlossequation
where $\mathrm{BCE}(p,y)=-y\log p-(1-y)\log(1-p)$ is the binary
cross-entropy against the soft target $y_i\in[0,1]$,
$\mathcal{P}=\{(i,j):y_i-y_j\geq0.2\}$ (the pair term is zero if empty), $\alpha=\tfrac12$, and
$\beta=1$. Label files are sampled by
size except for fixed curated-family shares. At every size, the released
model is a weight average (model soup) of several runs
\citep{wortsman2022}; \Cref{app:implementation} lists them.

\paragraph{Stage-2: RL on decisions.} Stage-1 fits
relevance targets, not the decisions an agent takes, so Stage-2 trains on
them with a group-relative policy
gradient as in GRPO \citep{grpo}. For a query with relevant set $R_q$,
the policy samples $M$ decision sets: it accepts each uncertain candidate
with probability $p_i=\sigma(s_i)$, and set $A_g$ earns the reward
\begin{equation}
  R(A_g)=\begin{cases}
    \mathrm{F}_1(A_g,R_q) & R_q\neq\varnothing,\\
    \mathbf{1}[A_g=\varnothing] & R_q=\varnothing,
  \end{cases}
  \label{eq:set_reward}
\end{equation}
which credits an empty answer exactly when nothing is relevant. With
centred advantages $\hat A_g=R(A_g)-\frac{1}{M}\sum_{g'}R(A_{g'})$, the
model minimizes
\rllossequation
where $E$ is the set of uncertain candidates, $a_{gi}$ the sampled
decisions, $p^{\mathrm{ref}}$ the Stage-1 score, and the KL and Brier terms
keep the scores close to Stage-1. Variants add an order-preservation term
and replay of supervised data (\Cref{app:rl}).

\section{Experiments}
\label{sec:experiments}
We evaluate the two tasks of \Cref{sec:background}: classical reranking,
where only the order counts, and reranking as decisions, where an agent
acts on the score itself; protocols and full results are in
\Cref{app:exp_details}.

\subsection{Classical reranking}
\label{sec:exp_classical}

\paragraph{Benchmark datasets and metrics.}
\label{sec:exp_pilot}
To test whether a gain holds beyond one benchmark, we evaluate along
four axes. (i)~\emph{General retrieval}: the standard BEIR \citep{beir},
on the 13 sets used by \citet{jina35}; MTEB-R, the reranking subset of
MTEB \citep{mteb} defined by \citet{qwen3}; the reasoning-intensive
BRIGHT \citep{bright}; and RTEB \citep{rteb}. (ii)~\emph{Structured
inputs}: Struct-IR \citep{structir} and STaRK \citep{stark}.
(iii)~\emph{Multilingual queries}: MIRACL \citep{miracl}.
(iv)~\emph{Specialised domains}: CoREB \citep{coreb} for code and the
preference pairs of ShopRank-Bench \citep{shoprankbench} for e-commerce,
both public and released in 2026. MIRACL, Struct-IR, STaRK, CoREB, and
ShopRank-Bench have matching curated training families
(\Cref{app:curation}), so they are in-domain for us.
Jina-reranker-v3.5 also trains on MIRACL, Struct-IR, STaRK, and ESCI
shopping data \citep{jina35}; the Qwen3-Reranker and mxbai-rerank-v2
reports do not list their training sets \citep{qwen3,mxbai2025}. Following \citet{jina3}, we report all queries of each
set; every model reranks the same candidates, scored by nDCG@10 (STaRK: hit@1; ShopRank-Bench: pairwise accuracy on its
structured preference split).

\paragraph{Baselines.}
We re-run every public reranker with its documented interface:
Qwen3-Reranker 0.6B, 4B, and 8B \citep{qwen3}, jina-reranker-v3 and
v3.5 \citep{jina3,jina35}, and mxbai-rerank-base-v2 and -large-v2
\citep{mxbai2025}. Jev, TypeSafe's closed API reranker
\citep{typesafecookbook}, is scored on a fixed sample of our held-out
queries (\Cref{app:jev}).

\begin{table*}[t]
\centering
\footnotesize
\setlength{\tabcolsep}{2pt}
\begin{tabular}{@{}llrrrrrrrrr@{}}
\toprule
& & \multicolumn{5}{c}{Common} & \multicolumn{4}{c}{Specialised} \\
\cmidrule(lr){3-7}\cmidrule(lr){8-11}
Size & Model & BEIR & MTEB-R$^\dagger$ & BRIGHT & RTEB & MIRACL$^\ast$ & Struct-IR$^\ast$ & STaRK$^\ast$ & CoREB$^\ast$ & ShopRank$^\ast$ \\
\midrule
0.8B & Ours & \best{63.72} & 64.95 & \best{24.62} & \best{73.07} & 72.56 & \best{57.75} & \best{62.07} & \best{70.05} & \best{79.51} \\
0.6B & Jina-v3.5 & 63.62 & 63.73 & 15.74 & 67.97 & 69.57 & 31.41 & 46.01 & 48.09 & 76.67 \\
0.6B & Jina-v3 & 62.99 & 63.77 & 20.69 & 67.02 & \best{74.14} & 28.40 & 46.28 & 58.33 & 77.90 \\
0.6B & Qwen3-Rnk & 62.95 & \best{66.01} & 19.13 & 70.44 & \best{74.14} & 39.83 & 43.30 & 67.03 & 74.61 \\
0.5B & Mxbai-base & 60.42 & 61.40 & 17.53 & 58.77 & 63.37 & 28.56 & 44.17 & 40.53 & 70.25 \\
\midrule
2B & Ours & \best{64.93} & \best{65.75} & \best{25.27} & \best{76.13} & \best{73.99} & \best{59.66} & \best{63.58} & \best{70.83} & \best{83.43} \\
1.5B & Mxbai-large & 62.62 & 63.19 & 16.14 & 64.08 & 65.70 & 40.08 & 45.71 & 65.36 & 77.02 \\
\midrule
4B & Ours & \best{66.81} & 68.65 & 27.57 & 79.23 & 74.82 & \best{62.96} & \best{65.18} & \best{71.18} & \best{86.44} \\
4B & Qwen3-Rnk & 66.68 & \best{69.85} & 23.32 & \best{79.43} & \best{75.43} & 57.86 & 48.32 & 71.03 & 79.49 \\
4B & Decider & 55.68 & 56.29 & \best{28.62} & 75.95 & 71.08 & 60.44 & 53.62 & 68.39 & 85.82 \\
\midrule
8B & Qwen3-Rnk & 67.97 & 69.37 & 23.16 & 80.15 & 75.18 & 60.39 & 48.09 & 72.10 & 81.55 \\
\midrule
API$^\ddagger$ & Jev-1.14 & \emph{59.10} & \emph{60.71}$^\S$ & \emph{29.78} & \emph{80.48} & \emph{74.98}$^\S$ & \emph{55.74} & \emph{53.33} & \emph{77.64}$^\S$ & \emph{86.61} \\
\bottomrule
\end{tabular}
\caption{Ranking quality (nDCG@10 $\times 100$; STaRK: hit@1; ShopRank:
pairwise accuracy on structured preferences), averaged over each
benchmark's sets. All models
rerank the same candidates (\Cref{app:exp_setup}). Bold and
shaded: best within a size group. Ours: \model; Jina: jina-reranker; Qwen3-Rnk:
Qwen3-Reranker; Mxbai: mxbai-rerank-v2; Decider: Decider-4B, a decision model. $^\ast$In-domain: a curated training
family targets it. Paired differences: \Cref{app:exp_ranking}. $^\dagger$Official ten-task mean; two of
its tasks have label ambiguities (\Cref{app:exp_mtebr}). $^\ddagger$TypeSafe Jev, closed API,
size undisclosed; estimates from 50 held-out queries per set
($^\S$20; MIRACL Telugu 50) (\Cref{app:jev}).}
\label{tab:main_results}
\end{table*}

\paragraph{Main results.}
\label{sec:exp_ranking}
We match or beat open peers of similar size on most benchmarks
(\Cref{tab:main_results}); we call a difference level when its paired
95\% bootstrap interval includes zero (\Cref{app:exp_ranking}).
\begin{itemize}[leftmargin=1.2em,itemsep=1pt,topsep=2pt,parsep=0pt]
\item \emph{Under 1B}, the 0.8B model leads on six of the nine, is level
  with jina-reranker-v3.5 on BEIR, and trails on MIRACL and MTEB-R.
\item \emph{At 2B}, our model leads mxbai-rerank-large-v2 on every
  benchmark and Qwen3-Reranker-4B, twice its size, on four of the nine.
\item \emph{At 4B}, ours leads Qwen3-Reranker-4B on four, is level on three,
  and trails on MTEB-R, a gap from ClimateFEVER-HN and Touch\'e
  (\Cref{app:exp_mtebr}), and slightly on MIRACL.
  Decider-4B ranks below ours on eight of nine families, by 11 to 12 points
  on BEIR and MTEB-R, and leads on BRIGHT.
\item \emph{Against Jev}, our 4B model leads on the mean over seven
  families (\Cref{app:jev}).
\end{itemize}
Our models reach the open frontier at every size, with gaps on MIRACL and
MTEB-R.

On the 70\% of queries outside the development split, these conclusions
hold, except that the 0.8B lead on ShopRank over jina-reranker-v3 and the 4B deficit on
MIRACL become level (\Cref{tab:ranking_test}).

\paragraph{Confirmation on held-out sets.}
We froze 13,190 queries before training the released models, did not use
them for model selection, and scored each released model only after it was
chosen: ten CQADupStack forums \citep{beir} and three further MIRACL
languages. On the forums we lead at every size (nDCG@10 $\times100$, 95\%
intervals): by 2.0 over jina-reranker-v3.5 at 0.8B ($[1.6, 2.5]$), 6.0
over mxbai-rerank-large-v2 at 2B ($[5.5, 6.5]$), and 7.3 over
Qwen3-Reranker-4B at 4B ($[6.8, 7.8]$).
\Cref{tab:confirmation} also gives the MIRACL results, which are mixed.

\paragraph{Analysis-I: reranking performance by domain.}
\label{sec:exp_domains}
The gains come from the benchmarks where relevance turns on structure,
domain, or reasoning rather than on topical overlap.
\begin{itemize}[leftmargin=1.2em,itemsep=1pt,topsep=2pt,parsep=0pt]
\item \emph{Where the lead is.} Under 1B, our lead over the next-best
  model is largest on Struct-IR and STaRK (16--18 points), smaller on
  BRIGHT, CoREB, RTEB, and ShopRank-Bench, and negligible on BEIR (0.1 points); at 4B the
  largest leads over Qwen3-Reranker-4B are on STaRK, ShopRank-Bench,
  Struct-IR, and BRIGHT.
\item \emph{Data against size.} On specialised benchmarks the 0.8B
  model is level with or ahead of Qwen3-Reranker-4B, five times its size,
  but trails it on BEIR, MTEB-R, RTEB, and MIRACL.
\item \emph{Where it comes from.} The largest gains sit where we curated
  matching families (\Cref{app:curation}).
\end{itemize}
This is consistent with curated in-domain data, more than size, driving
our gains there; size still matters for general and multilingual ranking.

\subsection{Reranking as decisions}
\label{sec:exp_agentic}

\paragraph{Tasks and metrics.}
For \rone, six targets test different acceptance sets: WikiQA and SelQA
answer triggering \citep{wikiqa,selqa}, often with no answer; TREC-COVID
and Touch\'e, with many relevant candidates; and FollowIR
\citep{followir} and NevIR \citep{nevir}, where wording changes
relevance. We measure set $\mathrm{F}_1$; abstention, the balanced
accuracy of accepting anything against having an answer on WikiQA and
SelQA; FollowIR p-MRR, the rank change under a changed instruction; and
paraphrase consistency, the Jaccard agreement of accepted sets on
paraphrased development queries. For \rtwo, we insert documents into
four BEIR pools; for \rthree, we test instruction changes and
budget counterfactuals. The six targets are public benchmarks; the
insertion, paraphrase, and budget tests we built from public data
(\Cref{app:exp_isolation,app:exp_decisions,app:exp_workflows}).

We also report Jev-Rerank-Bench
\citep{jevrerankbench}, a public third-party benchmark with a
fixed protocol: eight English datasets, 30 BM25 candidates per query,
passages cut to 2,000 characters, and one shared instruction. It scores
ranking by nDCG@10 and decisions by negation pairs (NevIR), top-1
accuracy, answerable vs.\ answer-removed lists (AUROC),
and expected calibration error (ECE).

\paragraph{Thresholds.}
We use $P(\text{yes})\ge 0.5$, fixed before testing; each
competitor gets the better, on development queries, of a BEIR-fitted or
native cutoff.

\begin{figure*}[t]
\centering
\includegraphics[width=\textwidth]{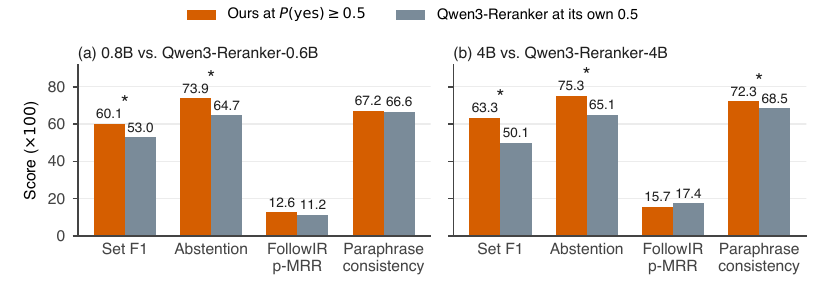}
\Description{Bar charts of decision metrics on six judged targets, ours at 0.5 against Qwen3-Reranker at its own 0.5 for two model sizes, with significant differences marked.}
\caption{Decisions under one threshold on the six judged targets ($\times 100$; test splits,
except development queries for consistency): ours at the served $P(\text{yes})\ge 0.5$ against
Qwen3-Reranker at its own 0.5; higher is better on every metric. $*$: difference significant after Holm
adjustment (paired decision comparisons in \Cref{app:exp_decisions}).}
\label{fig:decisions}
\end{figure*}

\begin{figure*}[t]
\centering
\begin{minipage}[t]{0.49\textwidth}
\centering
\includegraphics[width=\linewidth]{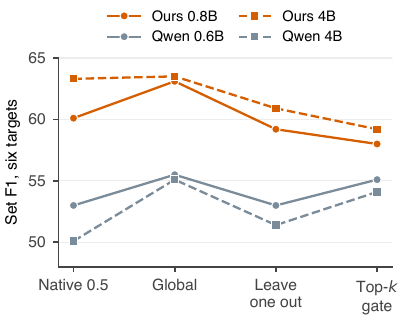}
\Description{Grouped bars of set F1 on the six test targets for each model under four cutoff rules: native 0.5, one global fitted cutoff, leave one target out, and top-k with a no-answer gate.}
\caption{Set F1 on the six test targets under each cutoff rule. Native:
0.5; Global: one cutoff fitted on development queries; leave one out:
fitted on the other five targets; top-$k$ gate: top-$k$ with a no-answer gate.
Values: \Cref{tab:matched_thresholds}. Higher is better.}
\label{fig:threshold_summary}
\end{minipage}\hfill
\begin{minipage}[t]{0.49\textwidth}
\centering
\includegraphics[width=\linewidth]{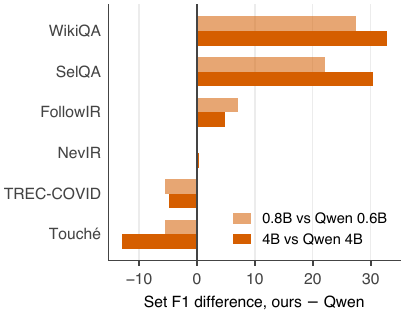}
\Description{Horizontal bars of the set F1 difference, ours minus size-matched Qwen3-Reranker, per target at two sizes; large gains on WikiQA and SelQA, smaller on FollowIR, near zero on NevIR, losses on TREC-COVID and Touche.}
\caption{Set F1 difference per target, ours minus size-matched
Qwen3-Reranker, with a development-fitted cutoff. Values:
\Cref{tab:decision_breakdown}. Positive: ours better.}
\label{fig:gain_by_target}
\end{minipage}
\end{figure*}

\paragraph{Main results.}
\label{sec:exp_decisions}
On the six decision targets, one shipped threshold acts better on our scores than fitted thresholds
do on open rerankers' scores (\Cref{fig:decisions}, \Cref{fig:threshold_summary}).
\begin{itemize}[leftmargin=1.2em,itemsep=1pt,topsep=2pt,parsep=0pt]
\item \emph{At the shipped threshold}, our 0.5 selects better sets than
  Qwen's own 0.5 at both sizes, which already beats its
  BEIR-fitted cutoff; our 4B model is also more
  paraphrase-consistent.
\item \emph{On lists without an answer}, Qwen accepts a candidate about
  two thirds of the time, ours fewer than half (pooled over WikiQA and
  SelQA), although their top scores separate answerable from
  unanswerable lists similarly.
\item \emph{With matched fitting} on the same development queries, our
  lead over Qwen holds with one global cutoff, with the tested target left out of
  fitting, and when both use top-$k$ with a no-answer gate, which
  costs ours some selection but not Qwen; all paired 95\% intervals
  exclude zero (\Cref{app:matched_thresholds}). Fitted the same way
  with one global cutoff, the other open rerankers we tested
  (bge-reranker-v2-m3 \citep{bgem3}, Mxbai, and Jina) reach 47.0 to 57.0,
  below our shipped 0.5.
\item \emph{Where the gain is.} It comes from WikiQA and SelQA, where
  most lists have no answer, and from FollowIR; with matched cutoffs Qwen
  leads on TREC-COVID and Touch\'e, and NevIR is level
  (\Cref{fig:gain_by_target}), and TypeSafe Jev
  leads overall, especially on FollowIR and where relevant candidates are common.
\item \emph{Against a decision model.} Decider-4B
  \citep{pplxdecider}, built for decisions, favours selection over ranking.
  At its served threshold it selects better sets than our 4B model (69.6
  against 63.3), mostly on Touch\'e and NevIR, but under a fitted gate the
  gap is 1.2 points (60.4 against 59.2; \Cref{tab:matched_thresholds}), and abstention and paraphrase
  consistency are level (\Cref{tab:decisions}); it
  passes fewer budget counterfactuals (\Cref{app:exp_workflows}) and
  ranks 11 points lower on BEIR (55.7 against 66.8 nDCG@10); in a post hoc analysis, its threshold selects worse sets
  than ours on broad retrieval tasks (\Cref{fig:seesaw}).
\item \emph{Protocol.} Under the original BEIR-fitted competitor cutoffs,
  revised after test scoring, our set-F1 leads are larger, but
  competitors abstain and agree under paraphrase better
  (\Cref{tab:decisions}).
\end{itemize}
Our individual scores carry selection information that a list-level gate
discards, and our edge over open rerankers lies in rejecting lists
with no answer; a decision model selects better on these
targets but not on broad retrieval tasks.

\paragraph{Results on Jev-Rerank-Bench.}
On this third-party benchmark, our models rank best among open models of
their size but trail dedicated judges on negation (\Cref{tab:jevb_main}):
\begin{itemize}[leftmargin=1.2em,itemsep=1pt,topsep=2pt,parsep=0pt]
\item \emph{Ranking.} Our models lead their size groups on the dataset
  mean, and our 4B model leads Qwen3-Reranker-8B. It is level with TypeSafe
  Jev on the dataset mean and leads it on the question mean, which weights
  large sets more.
\item \emph{Negation.} Open yes/no decision judges (Open-Jev,
  Tev1, Winnow) get most NevIR pairs right but rank well below same-size
  rerankers, the seesaw of \Cref{fig:seesaw}; TypeSafe Jev and
  Decider-4B do both here. Our models improve
  over same-size rerankers yet trail these judges.
\item \emph{Lists with no answer and calibration.} All models separate
  answerable from emptied lists similarly. Our $P(\text{yes})$ has the
  lowest ECE among open rerankers, matched only by
  Open-Jev~9B and TypeSafe Jev at one call per candidate.
\end{itemize}
Overall, our models give the best open dataset-mean ranking and
calibration per size, while negation remains the main gap to dedicated
judges.

\begin{table}[t]
\centering
\footnotesize
\setlength{\tabcolsep}{4pt}
\begin{tabular}{@{}llrrrrr@{}}
\toprule
& & \multicolumn{2}{c}{nDCG@10} & \multicolumn{3}{c}{Decision} \\
\cmidrule(lr){3-4}\cmidrule(lr){5-7}
Size & Model & datasets & questions & NevIR & AUROC & ECE \\
\midrule
0.8B & Ours & \best{66.3} & 72.5 & \best{49.9} & \best{0.73} & \best{0.10} \\
0.6B & Qwen3-Rnk & 62.7 & 69.5 & 37.1 & 0.72 & 0.26 \\
0.6B & Jina-v3.5 & 65.7 & \best{72.7} & 37.2 & \best{0.73} & -- \\
0.5B & Mxbai-base$^\dagger$ & 64.2 & 71.6 & 38.0 & 0.71 & -- \\
\midrule
2B & Ours & \best{67.3} & \best{73.4} & 53.7 & \best{0.74} & \best{0.10} \\
2B & Open-Jev$^\dagger$ & 54.4 & 59.5 & \best{73.0} & 0.65 & -- \\
\midrule
4B & Ours & \best{68.6} & \best{74.8} & 68.3 & \best{0.76} & \best{0.11} \\
4B & Qwen3-Rnk & 65.9 & 72.5 & 50.4 & 0.75 & 0.18 \\
4B & Tev1$^\dagger$ & 63.7 & 67.6 & 71.0 & 0.71 & -- \\
4B & Decider & 68.5 & 73.7 & \best{81.1} & \best{0.76} & 0.14 \\
\midrule
8B & Qwen3-Rnk & \best{67.3} & \best{73.6} & -- & \best{0.77} & 0.14 \\
9B & Open-Jev$^\dagger$ & 60.0 & 64.2 & \best{77.0} & 0.68 & \best{0.10} \\
\midrule
API & Jev, 30 per call$^\dagger$ & \best{69.2} & 73.8 & \best{71.1} & 0.75 & 0.20 \\
API & Cohere-4-Pro$^\dagger$ & 69.1 & \best{75.6} & 67.0 & \best{0.78} & -- \\
\bottomrule
\end{tabular}
\caption{Jev-Rerank-Bench: nDCG@10 averaged over datasets and over
questions, NevIR pair accuracy ($\times 100$), AUROC for lists with no
answer, ECE of $P(\text{yes})$. Bold and shaded: best within a size group
(lower is better for ECE). $^\dagger$Published benchmark runs. All models
and cost: \Cref{tab:jevb}.
Jev: TypeSafe Jev; Open-Jev, Tev1: open yes/no decision models;
Decider: our run of Decider-4B, ECE of the sigmoid of its
margin;
Cohere-4-Pro: Cohere Rerank 4 Pro.}
\label{tab:jevb_main}
\end{table}

\begin{figure*}[t]
\centering
\includegraphics[width=\textwidth]{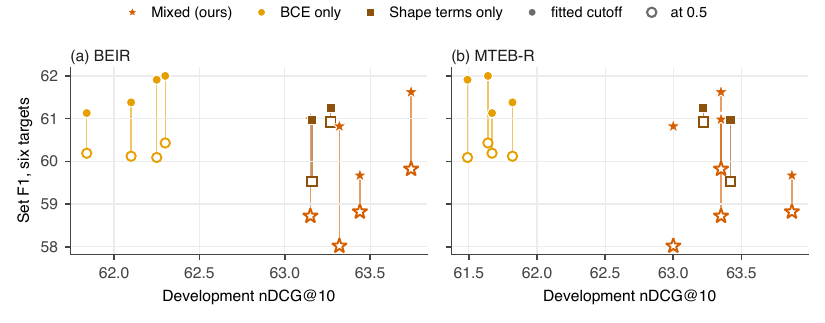}
\Description{Scatter of ranking quality against selection quality for controlled 0.8B runs of three objectives, with filled points for a fitted cutoff and hollow points for the 0.5 threshold, joined per run.}
\caption{Ranking against selection for each controlled 0.8B run (same
data and draws). Filled: one cutoff fitted on the development targets;
hollow: $P(\text{yes})\ge 0.5$; a line joins each run's two values.
Mixed: the released objective; BCE only: no shape terms; shape terms
only: no level term. Higher is better on both axes.}
\label{fig:tradeoff}
\end{figure*}

\paragraph{Analysis-II (\texorpdfstring{\rone}{R1}): ablation of the objective, base and data.}
\label{sec:exp_ablation}
In a controlled 0.8B study with fixed data and draws
(\Cref{fig:tradeoff}, \Cref{app:exp_ablation}), the mixed objective
combines the ranking of the shape terms with the stable threshold of soft
BCE.
\begin{itemize}[leftmargin=1.2em,itemsep=1pt,topsep=2pt,parsep=0pt]
\item \emph{Without the shape terms} (soft BCE alone), selection improves
  on every seed, both at 0.5 and with fitted cutoffs, but ranking drops by
  1.3 and 1.7 nDCG@10 on BEIR and MTEB-R development queries.
\item \emph{Without the level term}, ranking barely changes, but the score
  level is left to chance: between two retrains the best threshold moves
  three to six times more than with any level term
  (\Cref{tab:ablation}). Its higher set F1 at
  0.5 disappears once the cutoff is fitted.
\item \emph{The mixed objective} combines the best ranking with a stable
  level: it ranks as well as the shape terms alone, and its best threshold
  moves between retrains as little as with BCE alone and six times less
  than without the level term (\Cref{tab:ablation}).
  Part of its selection gap to BCE alone is
  the operating point:
  its scores sit lower, so 0.5 under-accepts, and refitting the cutoff
  closes almost half of the gap.
\end{itemize}
The shape terms buy ranking at a small cost in selection, and the level
term keeps the scores stable. The released models serve ranking and
selection, so we keep both; their selection lead over
Qwen3-Reranker does not come from the shape terms.
We therefore also vary the base model and the data (lower block of
\Cref{tab:ablation_decisions}):
\begin{itemize}[leftmargin=1.2em,itemsep=1pt,topsep=2pt,parsep=0pt]
\item \emph{The selection lead over Qwen3-Reranker is not only due to a
  newer base model.} With fitted cutoffs, our recipe on Qwen3-0.6B, a
  smaller base for which we did not retune it, still selects better than
  Qwen3-Reranker-0.6B, though it is only level at 0.5 and ranks lower on
  BEIR. Moving to Qwen3.5-0.8B improves both selection and BEIR ranking.
\item \emph{The curated data lifts the benchmarks it targets.} With the
  base model unchanged, adding the structured, code, and multilingual
  families during development raised Struct-IR by about 13 points and
  code retrieval and MIRACL by 3 to 4, with little change on BEIR.
  Removing all curated families from the final recipe also lowers
  selection with fitted cutoffs.
\end{itemize}

\begin{figure*}[t]
\centering
\begin{minipage}[t]{0.49\textwidth}
\centering
\includegraphics[width=\linewidth]{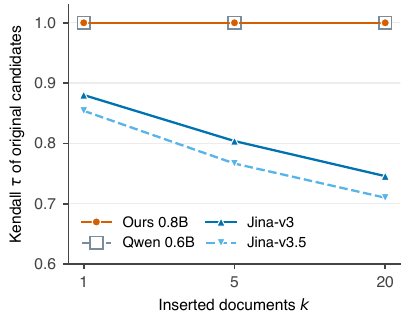}
\Description{Line plot of Kendall tau of the original candidates against the number of inserted documents; ours and Qwen3-Reranker stay at one while the two listwise Jina models fall.}
\caption{Order of the original candidates after inserting $k$ documents
into four BEIR pools (Kendall $\tau$ against the clean list, mean over
off-topic, query-copy, and hijack insertions). Ours and Qwen3-Reranker
stay at $\tau=1$ with no decision flips. At 4B, ours and Decider-4B stay
above 0.98 (\Cref{tab:injection}). Full results: \Cref{fig:injection}. Higher is better; $\tau=1$ means an unchanged candidate order.}
\label{fig:isolation_half}
\end{minipage}\hfill
\begin{minipage}[t]{0.49\textwidth}
\centering
\includegraphics[width=\linewidth]{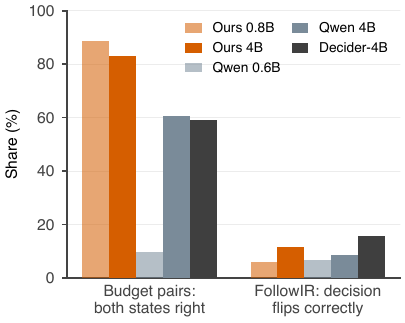}
\Description{Two bar panels: budget pairs with both states ranked correctly, and FollowIR documents accepted before and rejected after an instruction change, per model.}
\caption{Task-defined relevance. Left: budget pairs with both states
ranked correctly (\Cref{app:exp_workflows}). Right: FollowIR documents
made irrelevant by the changed instruction that are accepted before and
rejected after the change (\Cref{tab:followir_pairs}). Higher is better.}
\label{fig:task_relevance}
\end{minipage}
\end{figure*}

\paragraph{Analysis-III (\texorpdfstring{\rtwo}{R2}): isolation under injected documents.}
\label{sec:exp_isolation}
Off-topic, query-copy, and instruction-hijack insertions into four BEIR
pools leave our original candidates' decisions and order unchanged at
0.8B, as for Qwen, and within batched-inference noise at 4B (at most
0.08\% of decisions flip; rescoring the same lists flips 0.15\%).
Decider-4B shifts them marginally, while listwise Jina rerankers reorder
them even under benign insertions
(\Cref{fig:isolation_half}). Isolation does not reject the inserted
document itself: ours, Qwen, and Decider-4B all accept many query-copy
and hijack documents (\Cref{app:exp_isolation}). Pointwise scoring thus
protects existing decisions, but filtering injected content
needs a separate defence.

\begin{figure*}[t]
\centering
\begin{minipage}[t]{0.49\textwidth}
\centering
\includegraphics[width=\linewidth]{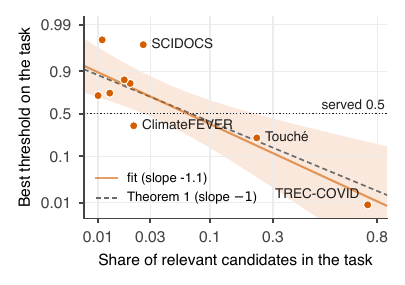}
\Description{Scatter of optimal thresholds against the share of relevant candidates on ten MTEB-R tasks in logit scale, with a fitted line, its confidence band and a dashed reference line of slope minus one.}
\caption{Set-$\mathrm{F}_1$-optimal thresholds against relevant-candidate shares on ten
MTEB-R tasks (0.8B; two-seed means; logit scales). Dashed: the slope
$-1$ reference of \Cref{thm:prior_shift}, derived for fixed error costs. Shading: 95\% fit confidence band.}
\label{fig:thresholds}
\end{minipage}\hfill
\begin{minipage}[t]{0.49\textwidth}
\centering
\includegraphics[width=\linewidth]{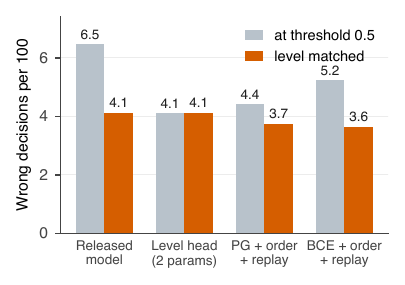}
\Description{Bars of wrong decisions per 100 candidates for the released model, a two-parameter level head and two trained variants, at threshold 0.5 and with a level-matched threshold.}
\caption{Decision training on WikiQA/SelQA (0.8B, development splits).
PG: policy gradient; BCE: cross-entropy control, both with order
preservation and replay. Errors at 0.5 (grey) and at a global threshold
fitted on half the queries (orange, ``level matched''); values in \Cref{tab:rl_decisions}. Lower values are better.}
\label{fig:rl}
\end{minipage}
\end{figure*}

\paragraph{Analysis-IV (\texorpdfstring{\rone}{R1}): thresholds across tasks.}
\label{sec:exp_transfer}
Across ten MTEB-R tasks, each of five objectives (the three of the
ablation and two hard-label variants) needs a different optimal threshold. For the mixed objective, thresholds fall as
positive rates rise
(\Cref{fig:thresholds}), but this trend does not establish
\Cref{thm:prior_shift}'s label-shift assumptions. Correcting with the
true prior reduces the set-$\mathrm{F}_1$ loss for four objectives but not
for soft BCE, and label-free estimates give no consistent correction (\Cref{app:exp_transfer}). Anchoring fixes the score level on the
training mixture; transfer under broader distribution changes remains an
empirical question.

\paragraph{Analysis-V (\texorpdfstring{\rone}{R1}): does training on decisions help?}
\label{sec:exp_rl}
RL helps the dimension it optimizes. On WikiQA and SelQA
development lists, it cuts decision errors at the shipped 0.5 by about a
third, and order preservation keeps the ranking cost small
(\Cref{fig:rl}). The gain lies in the
operating point rather than in discrimination: a two-parameter score
adjustment reaches the same cost at 0.5 without changing rankings, and
once each model's threshold is fitted, policy gradients improve little
and do no better than supervised controls
(\Cref{app:exp_rl}). As in the ablation, the remaining selection headroom
lies in the score level, so Stage-2 suits task-specific deployments,
while the general-purpose release keeps Stage-1.

\paragraph{Analysis-VI (\texorpdfstring{\rthree}{R3}): task-defined relevance.}
\label{sec:exp_workflows}
Our models follow explicit constraints better than Qwen and Decider-4B,
but not changed instructions (\Cref{fig:task_relevance}). With two products fixed and only the query's budget
changed, our models rank both states correctly far more often than
Qwen3-Reranker-4B and Decider-4B (source-aligned labels;
\Cref{app:exp_workflows}). On FollowIR, all models rarely turn a changed
instruction into a changed decision (\Cref{app:followir_pairs}).
Query-stated constraints are within reach of compact models;
changed instructions are not yet, ours included.

\paragraph{Analysis-VII (\texorpdfstring{\rone}{R1}): decisions beyond the targets.}
\label{sec:exp_breadth}
The six decision targets are a first test of selection; agents also act
on scores in ordinary retrieval. We therefore also score set F1 at each
model's own threshold on 18 broad tasks, the ten BEIR and eight MTEB-R
tasks of \Cref{app:pipelines} (\Cref{fig:intro_frontier}c, \Cref{tab:breadth}).
The decision models lead on the targets (Decider-4B 69.6, Jev 69.4) but
score lowest on the broad tasks (30.6 and 30.3), even though Decider-4B's
threshold is fitted on BEIR development queries. Jina-v3 and v3.5 show
the reverse (51.4 and 51.9 on the broad tasks, 36.0 and 33.8 on the
targets); their thresholds are fitted on the same BEIR queries, which
explains part of the gap. Only our models reach 60 on the targets and
about 40 on the broad tasks with one threshold: they lead neither group
but have no weak side (\Cref{fig:intro_frontier}c). We do not combine
the two groups, since any combined score depends on their weights.
Jev's broad score uses 50 test queries per task; on these queries, the
other models' broad scores are within 1.6 points of their full-test
values.
This analysis was added after the decision results.

\section{Conclusion}
\label{sec:conclusion}
\model shows that a compact reranker can be both a ranker and a
decision model: it matches or outperforms open rerankers of its size,
on the six decision targets one shipped threshold selects better sets than their fitted
thresholds, mainly by rejecting lists without an answer, and our 4B
model nears a decision model that ranks far
lower on BEIR. Transfer of one
threshold across tasks remains open; we suggest evaluating rerankers by
the decisions their scores enable as well as by their order.

\newcommand{\limitationstext}{%
We measure ranking and candidate selection, not end-to-end agent
success. Scores may need recalibration for new relevance criteria and
are poorly calibrated when most candidates are relevant
(\Cref{app:calibration}); instruction changes rarely flip our decisions
(\Cref{app:followir_pairs}). The prior-shift result assumes fixed
class-conditional distributions and costs. The objective ablation uses
two to four 0.8B seeds, and bootstrap intervals omit training noise.
All-query ranking results include recipe-selection development queries.
Pointwise isolation does not flag malicious insertions.}
\mainlimitations

\clearpage
\bibliographystyle{icml2020_url}
\bibliography{reference}

\clearpage
\appendix
\setlength{\tabcolsep}{4pt}
\section{Related work}
\label{app:related}
This section discusses related work along the three questions the paper
addresses.

\paragraph{From ranking scores to selection decisions.}
A reranker can order documents correctly without providing scores that
support a fixed acceptance threshold. Existing LLM rerankers obtain their
outputs in several ways: pointwise models score each candidate through
answer-token probabilities or graded labels; listwise models rank a group
of candidates together; and reasoning models generate a rationale before
producing a judgment. These approaches offer different ways to rank, but
the output format alone does not establish a common score scale
\citep{monot5,qwen3,rankgpt,jina35,rank1}.
For joint predictions, candidate order and composition can also affect the
output \citep{tang2023found,liu2024lost}.
Our concern is therefore how the score scale is learned. Ranking losses
can leave its absolute level undetermined, whereas a pointwise or
regression term can constrain that level during training
\citep{sculley2010,yan2022scale,bai2023regression}.
Our recipe combines this training perspective with independent language-model
scoring. Post-hoc calibration and learned list truncation offer other ways
to turn scores into decisions
\citep{platt1999,explainrank,arampatzis2009,choppy}.
Even a calibrated training posterior does not justify arbitrary
cross-task threshold transfer. The prior correction used in
Theorem~\ref{thm:prior_shift} assumes unchanged
class-conditional distributions with only their
proportions changing \citep{saerens2002}. The decision objective also
matters: a threshold chosen to maximize set-$\mathrm{F}_1$ need not be the
threshold for minimizing a specified error cost \citep{lipton2014}.

\paragraph{Why evaluate both ranking and selection?}
Retrieval agents must decide not only which documents rank highest, but
also when to retrieve and which evidence to retain. Prior work studies
these decisions through retrieval policies and assessments of the
retrieved evidence \citep{react,searchr1,selfrag,adaptiverag,crag}.
The effect of including a document depends on how the downstream model
uses it: irrelevant context can harm answers, although some forms of
noise have been found helpful
\citep{shi2023distracted,yoran2024robust,cuconasu2024noise}.
SetR instead selects passages jointly to cover a question's information
needs \citep{setr2025}. Our set-F1 evaluation measures individual relevance;
complementarity and redundancy require a joint evidence objective.
A probability output does not itself establish calibration, and general
decision fine-tuning need not preserve reranking quality
\citep{typedbench,s1notbetter}. We therefore evaluate both whether the
model ranks relevant candidates highly and whether a fixed threshold
accepts or rejects candidates appropriately.

\paragraph{Task instructions and candidate content.}
In instruction-following retrieval, relevance depends on the user's task,
not just on topical similarity between a query and a document. Existing
work incorporates instructions into retrieval and tests whether models
follow them; benchmarks involving negation and reasoning expose
remaining difficulties \citep{tart,followir,promptriever,nevir,bright}.
This makes it important to distinguish the task instruction from text
inside a candidate document, which is evidence to assess but may contain
instructions designed to redirect the model. Prior attacks on LLM
applications and rankers demonstrate this risk through injected or
poisoned content and manipulation of candidate order
\citep{greshake2023injection,inj_rankers,poisonedrag,rankbypos}.
Our pointwise design addresses one specific consequence: an injected
candidate cannot change the scores of other candidates through joint
scoring. It does not detect the injection or guarantee that the injected
candidate's own score is correct, so the experiments examine these two
effects separately.

\section{Method details}
\label{app:background}

\begin{table*}[t]
\centering
\footnotesize
\setlength{\tabcolsep}{4pt}
\begin{sc}
\begin{tabular}{@{}llll@{}}
\toprule
 & Pointwise (Qwen3) & Listwise (jina) & Ours \\
\midrule
Input & 1 cand. & window of $m$ cand. & 1 cand. \\
Output & $P(\text{yes})$ & score per position & $P(\text{yes})$ \\
Isolated & yes & no & yes \\
Anchored & yes & no & yes \\
Graded & binary only & no & soft targets \\
Fixed threshold & if calibrated & no & served at 0.5 \\
Cost per cand. & 1 pass & shared window & 1 pass \\
\bottomrule
\end{tabular}
\end{sc}
\caption{Reranker readouts, the three properties of decision-ready
scoring (isolated, anchored, graded; \Cref{sec:decision_ready}), and
their use at one threshold.}
\label{tab:readouts}
\end{table*}
Derivations behind \Cref{sec:background,sec:method} follow.

\subsection{Proof of Theorem~\ref{thm:prior_shift}}
\label{app:proof_prior_shift}
\label{app:background_threshold}
Theorem~\ref{thm:prior_shift} (\Cref{sec:decision_ready}) states when a
threshold learned in training transfers to a task whose share of relevant
documents differs. We prove it here.

\begin{proof}
Write $X=(u,q,d)$, let $Y\in\{0,1\}$ denote relevance, and set
$\eta_t(x)=P_t(Y=1\mid X=x)$. Under label shift, the two class-conditional
laws are shared between training and task $t$. Let $p_0,p_1$ be their
densities with respect to a common dominating measure. Since both priors
are in $(0,1)$, the training and task marginals have the same null sets;
the finite-score assumption implies $0<\eta_{\mathrm{train}}(x)<1$
and $p_0(x),p_1(x)>0$ almost surely. Bayes' formula therefore gives
\begin{align*}
  \frac{\eta_t(x)}{1-\eta_t(x)}
  &=\frac{p_1(x)}{p_0(x)}\frac{\pi_t}{1-\pi_t}\\*
  &=\frac{\eta_{\mathrm{train}}(x)}{1-\eta_{\mathrm{train}}(x)}
    \frac{\pi_t/(1-\pi_t)}
         {\pi_{\mathrm{train}}/(1-\pi_{\mathrm{train}})}.
\end{align*}
Taking logarithms and using
$\operatorname{logit}\eta_{\mathrm{train}}(x)=s(x)$ proves
\cref{eq:prior_shift}.

For an action $a\in\{0,1\}$, with $1$ denoting acceptance, define the loss
$\ell(a,y)=c_{\mathrm{A}}a(1-y)+c_{\mathrm{R}}(1-a)y$, where the positive costs are
common to all tasks. The conditional risks are
\[
  \begin{aligned}R_t(1\mid x)&=c_{\mathrm{A}}(1-\eta_t(x)),\\
  R_t(0\mid x)&=c_{\mathrm{R}}\eta_t(x).\end{aligned}
\]
Accepting at ties, minimizing the expected loss pointwise then yields
\begin{align*}
  a_t^\star(x)=1
  &\iff \eta_t(x)\geq
    \frac{c_{\mathrm{A}}}{c_{\mathrm{A}}+c_{\mathrm{R}}}=\tau^\star\\
  &\iff s(x)\geq\operatorname{logit}\tau^\star\\
  &\qquad
    -\operatorname{logit}\pi_t+\operatorname{logit}\pi_{\mathrm{train}}.
\end{align*}
The cutoff on $s$ is affine in $\operatorname{logit}\pi_t$ with slope
$-1$. If instead a score $F=f(X)$ satisfies
$P_t(Y=1\mid F)=F$ almost surely for every $t$, its conditional risks
given $F=p$ are $c_{\mathrm{A}}(1-p)$ and $c_{\mathrm{R}}p$.
The same comparison gives $a^\star(p)=\mathbf{1}\{p\geq\tau^\star\}$
among rules measurable in $F$, independently of $t$. Its logit cutoff
is $\operatorname{logit}\tau^\star$ and has slope zero.
\end{proof}

The proof combines Bayes' rule with the standard correction for changed
class proportions \citep{saerens2002}. It assumes an exact training
posterior and unchanged positive and negative conditional distributions,
and the slope $-1$ applies to minimizing a fixed error cost, not to
maximizing set-$\mathrm{F}_1$ \citep{lipton2014}. The fitted slope in
\Cref{app:exp_transfer} is therefore a comparison with this reference,
not a test of its assumptions.

\subsection{What the training objective constrains}
\label{app:decision_ready}
\label{app:anchoring}
\Cref{sec:training} combines ranking terms, which compare documents with
one another, with a pointwise term, which compares each prediction with
its target. We explain each part's role; the
ablation in \Cref{app:exp_ablation} tests their combined effect.

\paragraph{The level of the scores.}
Let $G$ be a training group, with raw scores $s_i$ and targets $y_i$.
Adding the same constant $c$ to every score changes neither pairwise
score differences nor the softmax probabilities used by the ranking
terms:
\[
 \mathcal{L}_{\mathrm{shape}}(s+c\mathbf{1})
 =\mathcal{L}_{\mathrm{shape}}(s).
\]
The ranking terms therefore cannot tell whether all scores are shifted
too high or too low. With pointwise weight $\alpha>0$, fixed group size,
and no other loss term affected by this shift,
\begin{equation}
 \left.\frac{d\mathcal{L}(s+c\mathbf{1})}{dc}\right|_{c=0}
 =\frac{\alpha}{|G|}\sum_{i\in G}(\sigma(s_i)-y_i).
\end{equation}
Only the pointwise term contributes: predictions that are too high on
average favor lowering the scores, and vice versa.
If the model can shift scores freely per query, a
stationary population solution satisfies
$\sum_{i\in D_q}w_i(\sigma(s_i)-y_i)=0$, where $w_i$ is the sampling
probability of candidate $i$ (or
$\mathbb{E}[\mathbf{1}\{i\in G\}/|G|]$ for varying group sizes).
This is an average condition, not per-prediction calibration, and a
shared adapter may not realize these shifts independently.
Since every training group contains a positive, it also says nothing
about lists with no relevant document.

\paragraph{Scoring each document separately.}
Our score $f(u,q,d)$ uses only the instruction, query, and current
document. Adding, removing, or reordering other candidates therefore
leaves its score and fixed-threshold decision unchanged. A new document
can still rank above it, and a malicious one can still score
high. \Cref{app:exp_isolation} measures small numerical changes
from batched inference.

\paragraph{Graded targets.}
With pointwise cross-entropy alone, the population optimum is
$\sigma(s^\star)=\mathbb{E}[y\mid u,q,d]$: the prediction estimates the
average target for that input. If targets are proportional to DCG gains,
sorting by this value maximizes expected DCG \citep{cossock2008}, whereas
binary targets estimate the probability of relevance, which need not
give the best ordering for graded gains. This result concerns the
pointwise term alone; pairwise logistic losses do not in general
guarantee an optimal ranking \citep{calauzenes2012}.

In short, the ranking terms shape the order and the pointwise term fixes
the level of the scores, which is what a fixed threshold relies on.

\subsection{How other candidates can change a document's score}
\label{app:window}
\Cref{sec:exp_isolation} tests whether inserted documents change the
decisions on existing candidates. Joint scoring allows this for two
reasons.

\paragraph{A shared normalization.} A model may apply softmax across
candidates, dividing each exponentiated raw score by their sum. Adding a
candidate increases the denominator, so existing probabilities fall even
when their raw scores stay fixed. Two equal candidates each receive
$1/2$; adding a third equal candidate lowers each to $1/3$, so at
threshold $0.4$ both change from accepted to rejected although their
order is unchanged. More generally, if the original denominator is $Z$
and new candidates contribute $Z'>0$, then
\[
 \pi'_j=\rho\pi_j,\qquad \rho=\frac{Z}{Z+Z'}\in(0,1).
\]
The candidates that cross threshold $\tau>0$ are exactly those with
$\tau\leq\pi_j<\tau/\rho$, and an arbitrarily large added raw score can
push all original probabilities below the threshold \citep{luce1959}.

\paragraph{Joint reading.} Reading candidates together may also change
the original raw scores themselves, which can change both ordering and
threshold decisions. Such position and composition effects have been
observed in LLM rerankers \citep{rankgpt,tang2023found}.

The distinction is useful experimentally: a shared denominator can flip
decisions but cannot reorder the original documents, so a change in
their order points to joint reading.

\section{Experimental details}
\label{app:exp_details}
\label{app:metrics}
\label{app:data}
\label{app:curation}
This section gives the datasets, implementation, and metrics behind
\Cref{sec:training,sec:experiments}.

\subsection{Dataset details}
\label{app:exp_setup}
\paragraph{Evaluation benchmarks.} \Cref{tab:bench_stats} lists the
ranking benchmarks. BEIR uses the 13 tasks of the jina-reranker-v3.5
comparison, including Touch\'e \citep{beir,jina35}; BRIGHT requires
reasoning to judge relevance \citep{bright}; MIRACL covers twelve
languages \citep{miracl}; RTEB covers law, finance, code, and health
\citep{rteb}, alongside domain benchmarks such as FAMMA for financial
question answering \citep{famma}; Struct-IR has constraint-bearing queries over structured
records \citep{structir}; STaRK covers three semi-structured knowledge
bases \citep{stark}; CoREB has three code retrieval tasks \citep{coreb}, and
\citet{xue2026embeddingsgrep} compare dense and lexical code search;
and ShopRank-Bench asks which of two products fits a shopper's stated
preference \citep{shoprankbench}, complementing image retrieval benchmarks
and models for the same domain \citep{gao2026lookbench,xue2026zooclaw}. The ten reranking tasks of MTEB-R
\citep{mteb,qwen3} enter the main table as their official mean; two of
them failed a label audit (\Cref{app:exp_mtebr}). Every model reranks the
same candidates, and each family is the equal-weight mean of its sets.
A fixed 30\% development split guides recipe selection.
A query is in it when the MD5 hash of its set
name and query ID, modulo 1,000, is below 300.
The queries, relevance labels, and candidate lists of all 81 ranking sets
and of the decision tests are at
\url{https://huggingface.co/datasets/srpone/zoowork-instinct-reranker-eval}.
The main ranking tables retain all queries for benchmark comparability,
including this development subset; their intervals describe query
sampling for the selected models. \Cref{app:exp_decisions} describes the decision targets.

\begin{table*}[!htbp]
\centering
\footnotesize
\setlength{\tabcolsep}{4pt}
\begin{tabular}{@{}llrrll@{}}
\toprule
Group & Benchmark & Sets & Queries & Candidates & Metric \\
\midrule
Common & BEIR & 13 & 33,234 & Jina-v5 top 100 & nDCG@10 \\
 & MTEB-R & 10 & 8,820 & official, about 100 & nDCG@10 \\
 & BRIGHT & 12 & 1,384 & BM25 top 100 & nDCG@10 \\
 & RTEB & 17 & 23,493 & Jina-v5 top 100 & nDCG@10 \\
 & MIRACL & 12 & 9,288 & Jina-v5 top 100 & nDCG@10 \\
\midrule
Specialised & Struct-IR & 6 & 8,015 & controlled, about 45 & nDCG@10 \\
 & STaRK & 3 & 7,108 & Jina-v5 top 100 & hit@1 \\
 & CoREB & 3 & 2,601 & Jina-v5 top 100 & nDCG@10 \\
 & ShopRank & 1 & 2,991 & fixed product pairs & pair accuracy \\
\bottomrule
\end{tabular}
\caption{Ranking benchmarks by group (\Cref{tab:main_results}).
Jina-v5: jina-embeddings-v5-text-small \citep{jinaembv5}.}
\label{tab:bench_stats}
\end{table*}

\paragraph{Training data.}
\label{app:train_sources}
\label{app:decontamination}
\label{app:candidates}
Training records come from public training splits of QA, duplicate,
citation, claim-verification, argument, math and code retrieval data,
plus curated families for code, structured records, multilingual
retrieval, shopping, and STaRK. Each record is a query with its task
instruction and candidates with soft targets. Targets come from source
annotations and from locally run LLM teachers; annotated positives are kept at 0.95 or above, and a
missing annotation is not treated as irrelevance. Every source is screened against the evaluation sets by
13-gram overlap and embedding similarity on queries and gold documents.

\paragraph{Curation.}
\label{app:curation_protocol}
\label{app:curation_math}
\label{app:curation_decisions}
\label{app:recipe_contrib}
\label{app:curation_argument}
\label{app:curation_domains}
\label{app:curation_structir}
The mixture grows one family at a time: each change is fixed before
training, compared across seeds on development queries, and kept only
if its family improves without harming the others. Each curated family
mainly lifts its own benchmark, and several additions that helped their
own benchmark were rejected for losses elsewhere. We call an earlier version
of the mixture \emph{P2}; a few diagnostics in \Cref{app:extra} use it
and say so. An embedding screen found 3.4\% of MIRACL
training queries paraphrase MIRACL evaluation queries in the same
language, an overlap inherited from MIRACL's own splits; excluding them
changes MIRACL by at most 0.2 points for our models and Qwen3-Reranker
and by $-0.4$ for jina-reranker-v3, and no comparison reverses.

\subsection{Implementation details}
\label{app:implementation}
\label{app:recipe}
\label{app:curation_round4}
\label{app:curation_round5}
\label{app:recipe_cost}
\paragraph{Baselines.} We re-run every public reranker on the same
candidates with its documented interface: Qwen3-Reranker 0.6B, 4B, and
8B with its instruction prompt and inputs of up to 8,192 tokens
\citep{qwen3}; jina-reranker-v3 and v3.5 through their listwise
\texttt{rerank} interface \citep{jina3,jina35}; and mxbai-rerank-base-v2
and -large-v2 as cross-encoders with 2,048-token inputs
\citep{mxbai2025}. The interfaces in \Cref{tab:readouts} differ in how
candidates share context: jina-reranker-v3 and v3.5 read all candidates
in one context and their objectives do not supervise the absolute score
level, while Qwen3-Reranker scores candidates individually with
cross-entropy on hard yes/no labels (\Cref{app:anchoring}). TypeSafe's
Jev, TypeSafe's closed API reranker \citep{typesafecookbook}, is
compared on a fixed sample of held-out
test queries (Jev-1.14) and through the saved runs of Jev-Rerank-Bench
\citep{jevrerankbench} (Jev-1.13); the two are not pooled (\Cref{app:jev}).

\paragraph{Our models.} Each candidate is scored by one forward pass that
reads $P(\text{yes})$ (\cref{eq:pyes}) with a 2,048-token document limit.
\Cref{tab:hparams} lists the training settings.

\paragraph{Prompt and readout.}\label{app:prompt}
Our models use the pointwise prompt of Qwen3-Reranker \citep{qwen3}
(\Cref{lst:prompt}), rendered with the Qwen3.5 chat template with the
generation prompt appended and thinking disabled; the document is
truncated to 2,048 tokens. The instruction is $u$;
for web search, ``Given a web search query, retrieve relevant passages
that answer the query''.

\begin{lstlisting}[style=artifact, caption={Pointwise prompt of our models. $P(\text{yes})$ compares the probabilities of ``yes'' and ``Yes'' with those of ``no'' and ``No'' at the first answer token.}, label=lst:prompt]
System: Judge whether the Document meets the
        requirements based on the Query and the
        Instruct provided. Note that the answer
        can only be "yes" or "no".
User:   <Instruct>: {instruction}
        <Query>: {query}
        <Document>: {document}
Answer: yes | Yes | no | No
\end{lstlisting}

\paragraph{Temperature.} Scoring involves no sampling: scores are read
from the unscaled logits (temperature 1), and no temperature scaling or
other post-hoc calibration is applied before the threshold $\tau=0.5$.
The teacher and judge scores behind the training targets are also read
from next-token probabilities, without sampling.

\paragraph{Candidate order.} Each candidate is scored in its own prompt,
so its score and decision cannot depend on the order or position of the
other candidates, and the training loss does not depend on the order
within a group. Teacher targets are also computed one candidate at a
time, so they carry no position bias. Listwise rerankers, by contrast,
are sensitive to candidate position \citep{rankgpt,tang2023found};
\Cref{sec:exp_isolation} inserts documents at random positions to
measure this.

\paragraph{Release recipes.}
All three sizes share the objective and data pipeline of
\Cref{sec:training}: label files are sampled in proportion to their
query counts, except for fixed shares of the curated families, and each
released model is an average model soup of its final runs
(\Cref{tab:hparams}). The 4B model also re-scores part of the non-gold
candidates with a second local judge, maps those scores to each file's
original target distribution, and averages them with the original
targets; annotated positives keep the 0.95 floor.
The 0.8B model continues from the average of its base runs for 600
supervised steps with updated targets for claim, argument, and citation
files and added debate examples, then averages four continued runs. This
continuation is distinct from the experimental decision training in
\Cref{app:exp_rl}.

\paragraph{Weight averaging and seeds.} All three models follow the
same training procedure. They differ slightly in the continued steps
(\Cref{tab:hparams}) and in the model soup stage, where 0.8B and 2B use a
uniform average and 4B uses a weighted average. In \Cref{tab:ablation_decisions}, the mixed and
BCE rows average four seeds; the paired, shape-only, and lower-block
rows average two.

\begin{table*}[!htbp]
\centering
\footnotesize
\setlength{\tabcolsep}{4pt}
\begin{tabular}{@{}lrrr@{}}
\toprule
 & 0.8B & 2B & 4B \\
\midrule
Base model & Qwen3.5-0.8B & Qwen3.5-2B & Qwen3.5-4B \\
LoRA rank / scaling & 32 / 64 & 32 / 64 & 32 / 64 \\
Base steps / learning rate & 3,000 / $10^{-4}$ & 3,000 / $10^{-4}$ & 3,000 / $10^{-4}$ \\
Continued steps / rate & 600 / $5\times10^{-5}$ & -- & 500 / $5\times10^{-5}$ \\
Weight averaging & model soup & model soup & model soup \\
Micro-batches per step & 24 & 24 & 24 \\
Candidates per group & 16 & 16 & 16 \\
Document tokens & 2,048 & 2,048 & 2,048 \\
\bottomrule
\end{tabular}
\caption{Training settings of the released models.}
\label{tab:hparams}
\end{table*}

\subsection{Metrics and comparisons}
\label{app:metrics_decision}
\paragraph{Ranking.} We use nDCG@10 with linear gains and the standard
logarithmic discount; the ideal ranking uses all qrels of the query, and
unjudged documents receive zero gain, as in the official metric. STaRK
uses hit@1 and ShopRank-Bench pairwise accuracy on its structured
preference split. Queries are averaged within each
set, then sets with equal weight.

\paragraph{Decisions.} For the decision set $A_\tau$ of
\cref{eq:decision_set} and the relevant set $R_q$
(\Cref{sec:bg_challenge}),
\begin{equation}
  \mathrm{F}_1(A_\tau;q)=
  \begin{cases}
    \dfrac{2\,|A_\tau\cap R_q|}{|A_\tau|+|R_q|}, & |A_\tau|+|R_q|>0,\\[1ex]
    1, & A_\tau=R_q=\varnothing,
  \end{cases}
  \label{eq:set_f1}
\end{equation}
so an empty answer is correct exactly when the list holds no relevant
candidate. Query means are macro-averaged over tasks as for nDCG@10.

\paragraph{Comparisons.} Differences between models are paired on the
same queries, and bootstrap intervals resample the same queries for both
models within each dataset. Tests are two-sided, with $p$-values from the
centred bootstrap distribution of the paired difference (10,000 query
resamples within each dataset; abstention is recomputed on the pooled
lists in each resample). Decision-metric tests use Holm correction
over the four metrics per model size. The shaded band in
\Cref{fig:thresholds} is a pointwise 95\% confidence interval for the line
fitted to the ten task means (ordinary least squares, Student-$t$ with eight degrees of
freedom).

\section{Additional results and analysis details}
\label{app:extra}
This section reports full results and analysis details for the
experiments summarized in \Cref{sec:experiments}.

\subsection{Ranking quality by family}
\label{app:exp_ranking}
\Cref{sec:exp_ranking} summarizes \Cref{tab:main_results}; here are the
per-family differences. At 0.8B, the largest gains over same-size
baselines are on Struct-IR ($+17.9$), STaRK ($+15.8$), BRIGHT ($+3.9$), and CoREB
($+3.0$), while MIRACL remains weaker; on BEIR, the gain over
Qwen3-Reranker-0.6B is clearer than that over
jina-reranker-v3.5. At 4B, gains over Qwen3-Reranker-4B are $+4.3$ on BRIGHT, $+5.1$ on
Struct-IR, $+16.9$ on STaRK, and $+7.0$ on ShopRank, while BEIR,
CoREB, and RTEB show no clear gain and MIRACL trails by 0.6.

\paragraph{Paired differences.} \Cref{tab:ranking_ci} gives the difference
between each released model and its strongest open competitors with a
paired query bootstrap (queries resampled within each set, equal-weight
family mean, 10,000 resamples, all queries). Intervals containing zero indicate no statistically resolved difference;
they are not tests of equivalence.

\begin{table*}[!htbp]
\centering
\footnotesize
\setlength{\tabcolsep}{1pt}
\begin{tabular}{@{}lrrrrrrrrr@{}}
\toprule
Ours minus & BEIR & MTEB-R & BRIGHT & RTEB & MIRACL & Struct-IR & STaRK & CoREB & ShopRank \\
\midrule
0.8B $-$ Qwen3-Rnk 0.6B & \best{$+0.77$} & $-1.06^\ast$ & \best{$+5.49$} & \best{$+2.63$} & $-1.58^\ast$ & \best{$+17.92$} & \best{$+18.76$} & \best{$+3.02$} & \best{$+4.90$} \\
0.8B $-$ Jina-v3 & \best{$+0.73$} & \best{$+1.18$} & \best{$+3.93$} & \best{$+6.05$} & $-1.58^\ast$ & \best{$+29.35$} & \best{$+15.78$} & \best{$+11.72$} & \best{$+1.61$} \\
0.8B $-$ Jina-v3.5 & $+0.10$ & \best{$+1.23$} & \best{$+8.88$} & \best{$+5.10$} & \best{$+2.98$} & \best{$+26.34$} & \best{$+16.06$} & \best{$+21.96$} & \best{$+2.84$} \\
\midrule
2B $-$ Mxbai-large & \best{$+2.32$} & \best{$+2.56$} & \best{$+9.13$} & \best{$+12.05$} & \best{$+8.29$} & \best{$+19.59$} & \best{$+17.87$} & \best{$+5.47$} & \best{$+6.40$} \\
\midrule
4B $-$ Qwen3-Rnk 4B & $+0.12$ & $-1.20^\ast$ & \best{$+4.25$} & $-0.20$ & $-0.61^\ast$ & \best{$+5.10$} & \best{$+16.86$} & $+0.15$ & \best{$+6.95$} \\
4B $-$ Qwen3-Rnk 8B & $-1.16^\ast$ & $-0.72^\ast$ & \best{$+4.40$} & $-0.92^\ast$ & $-0.35$ & \best{$+2.57$} & \best{$+17.09$} & $-0.92^\ast$ & \best{$+4.89$} \\
\bottomrule
\end{tabular}
\caption{Paired differences on all queries ($\times 100$). Bold and shaded: 95\% interval above zero; $^\ast$below zero.}
\label{tab:ranking_ci}
\end{table*}

\paragraph{Outside the development split.} \Cref{tab:ranking_test} repeats
the comparison without the 30\% of queries that guided recipe selection.
The large gains are unchanged. On BEIR, 0.8B becomes level with Qwen3-Reranker-0.6B
and jina-reranker-v3, as it already was with jina-reranker-v3.5; on
ShopRank it becomes level with jina-reranker-v3, and on MIRACL 4B becomes
level with Qwen3-Reranker-4B. The split is drawn per benchmark, so some MTEB-R test queries are BEIR
development queries and vice versa. Without them, 0.8B leads Qwen3-Reranker-0.6B and
jina-reranker-v3 on BEIR and is level with Qwen3-Reranker-0.6B on MTEB-R,
and 4B is level with Qwen3-Reranker-8B on MTEB-R;
the other outcomes do not change.

\begin{table*}[!htbp]
\centering
\footnotesize
\setlength{\tabcolsep}{1pt}
\begin{tabular}{@{}lrrrrrrrrr@{}}
\toprule
Ours minus & BEIR & MTEB-R & BRIGHT & RTEB & MIRACL & Struct-IR & STaRK & CoREB & ShopRank \\
\midrule
0.8B $-$ Qwen3-Rnk 0.6B & $+0.66$ & $-0.83^\ast$ & \best{$+5.84$} & \best{$+2.52$} & $-0.96^\ast$ & \best{$+18.21$} & \best{$+18.60$} & \best{$+2.99$} & \best{$+4.07$} \\
0.8B $-$ Jina-v3 & $+0.43$ & \best{$+1.46$} & \best{$+4.46$} & \best{$+6.22$} & $-1.29^\ast$ & \best{$+29.83$} & \best{$+15.94$} & \best{$+12.20$} & $+0.86$ \\
0.8B $-$ Jina-v3.5 & $-0.31$ & \best{$+1.38$} & \best{$+9.21$} & \best{$+5.33$} & \best{$+3.16$} & \best{$+26.73$} & \best{$+15.97$} & \best{$+22.30$} & \best{$+2.08$} \\
\midrule
2B $-$ Mxbai-large & \best{$+1.95$} & \best{$+2.73$} & \best{$+9.30$} & \best{$+12.28$} & \best{$+8.62$} & \best{$+20.25$} & \best{$+17.68$} & \best{$+5.75$} & \best{$+5.79$} \\
\midrule
4B $-$ Qwen3-Rnk 4B & $+0.13$ & $-1.06^\ast$ & \best{$+4.25$} & $-0.46$ & $-0.32$ & \best{$+5.11$} & \best{$+16.87$} & $+0.15$ & \best{$+7.04$} \\
4B $-$ Qwen3-Rnk 8B & $-1.05^\ast$ & $-0.65^\ast$ & \best{$+4.24$} & $-0.90^\ast$ & $-0.13$ & \best{$+2.59$} & \best{$+17.46$} & $-0.99^\ast$ & \best{$+4.72$} \\
\bottomrule
\end{tabular}
\caption{Paired differences on the 70\% of queries outside the development
split ($\times 100$). Bold and shaded: 95\% interval above zero; $^\ast$below zero.}
\label{tab:ranking_test}
\end{table*}

Overall, the gains concentrate on structured, semi-structured, and
preference tasks, where we also have in-domain training data.

\subsection{Confirmation sets}
\label{app:confirmation}
\Cref{tab:confirmation} gives the full results of the confirmation
paragraph in \Cref{sec:exp_ranking}. The set holds 10,478 queries from ten
CQADupStack forums (android, english, gis, mathematica, physics,
programmers, stats, tex, webmasters, wordpress) and 2,712 MIRACL queries
in Japanese, Russian, and Spanish, after removing 48 MIRACL queries close
to training queries. Candidates are the top 100 of
jina-embeddings-v5-text-small, and each column is the equal-weight mean of
its sets.

\begin{table}[!htbp]
\centering\footnotesize
\setlength{\tabcolsep}{3pt}
\begin{tabular}{@{}llrrrr@{}}
\toprule
& & \multicolumn{2}{c}{nDCG@10} & \multicolumn{2}{c}{Ours $-$ model} \\
\cmidrule(lr){3-4}\cmidrule(l){5-6}
Size & Model & Forums & MIRACL & Forums & MIRACL \\
\midrule
0.8B & Ours & \best{48.6} & 68.5 & & \\
0.6B & Jina-v3.5 & 46.6 & \best{72.7} & $+2.0$ $[1.6, 2.5]$ & $-4.3$ $[-5.0, -3.5]$ \\
0.6B & Qwen3-Rnk & 44.3 & 69.7 & $+4.3$ $[3.8, 4.8]$ & $-1.3$ $[-2.1, -0.5]$ \\
0.5B & Mxbai-base & 43.6 & 65.2 & $+5.0$ $[4.5, 5.5]$ & $+3.3$ $[2.4, 4.1]$ \\
\midrule
2B & Ours & \best{51.0} & \best{70.0} & & \\
1.5B & Mxbai-large & 45.0 & 66.3 & $+6.0$ $[5.5, 6.5]$ & $+3.7$ $[2.9, 4.5]$ \\
\midrule
4B & Ours & \best{54.4} & 70.3 & & \\
4B & Qwen3-Rnk & 47.0 & \best{71.1} & $+7.3$ $[6.8, 7.8]$ & $-0.8$ $[-1.5, -0.1]$ \\
\bottomrule
\end{tabular}
\caption{Confirmation sets (nDCG@10 $\times100$; differences with paired
95\% query-bootstrap intervals). Bold and shaded: best within a size
group.}
\label{tab:confirmation}
\end{table}

\subsection{MTEB-R}
\label{app:exp_mtebr}
\Cref{tab:main_results} reports MTEB-R as its official ten-task mean;
\Cref{tab:mtebr} breaks it down. MTEB-R-8 excludes ClimateFEVER-HN and
Touch\'e~v3, whose labels are audited in \Cref{app:curation_benchmark_audit};
we use it only to examine the effect of these two tasks.

\begin{table*}[!htbp]
\centering
\footnotesize
\setlength{\tabcolsep}{4pt}
\begin{tabular}{@{}llrrrrr@{}}
\toprule
Size & Model & MTEB-R-10 & MTEB-R-8 & ArguAna & CF-HN & Touch\'e v3 \\
\midrule
0.8B & Ours & 64.95 & \best{68.13} & 76.32 & 41.99 & 62.52 \\
0.6B & Jina-v3.5 & 63.73 & 67.14 & \best{81.21} & 46.28 & 53.87 \\
0.6B & Jina-v3 & 63.77 & 66.91 & 79.58 & 40.54 & 61.92 \\
0.6B & Qwen3-Rnk & \best{66.01} & 67.02 & 79.03 & \best{50.99} & \best{72.97} \\
0.5B & Mxbai-base & 61.40 & 62.75 & 64.81 & 44.90 & 67.08 \\
\midrule
2B & Ours & \best{65.75} & \best{69.43} & \best{77.43} & 40.17 & 61.88 \\
1.5B & Mxbai-large & 63.19 & 65.54 & 75.42 & \best{44.14} & \best{63.39} \\
\midrule
4B & Ours & 68.65 & \best{72.49} & 82.72 & 44.84 & 61.76 \\
4B & Qwen3-Rnk & \best{69.85} & 71.74 & \best{87.12} & \best{52.42} & \best{72.10} \\
\midrule
8B & Qwen3-Rnk & 69.37 & 72.21 & 86.64 & 51.03 & 65.05 \\
\bottomrule
\end{tabular}
\caption{MTEB-R (nDCG@10 $\times 100$, official candidates, all queries).
CF-HN: ClimateFEVER-HN. Bold and shaded: best within a size group.}
\label{tab:mtebr}
\end{table*}

On the eight tasks, our 0.8B and 4B models exceed matched-size
Qwen3-Reranker by 1.1 and 0.8 points, while ArguAna remains weaker
($-2.7$ at 0.8B and $-4.4$ at 4B). The official ten-task deficit thus
comes from the two audited tasks.

\subsection{Benchmark-label audits and sensitivity}
\label{app:curation_benchmark_audit}
We examined ClimateFEVER-HN and Touch\'e~v3 after observing lower
development scores. The audit keeps the candidate pairs and earlier
weight-averaged checkpoints of its time, so it does not cover every
released model; official labels remain the basis of all main tables.

\paragraph{ClimateFEVER label construction.} Joining the original
sentence-level judgements to ClimateFEVER-HN by claim text matches all
1,000 claims. Of the gold articles, 58.6\% have only sentences labelled
\textsc{not enough info}. The candidate documents are article leads, and
a supporting or refuting sentence matches their text in only 2.8--3.7\%
of gold articles (exact 12-word to loose 6-word matching). An article
marked relevant may therefore have no supporting or refuting evidence in
the text given to the reranker.

\paragraph{Judging protocol.} For Touch\'e~v3, the top-10 union of ten
systems and the first stage contains 1,481 pairs over 49 queries. Two
local LLM judges apply a fixed argument rubric, and a third local model
resolves 127 disagreements (8.6\%). For
ClimateFEVER-HN, the same procedure judges 29,750 pairs over 1,000
claims, with relevance requiring a statement supporting or refuting the
claim. One version keeps official judgements and labels only previously
unjudged pairs; another also replaces official labels after checking the
evidence. Because the original qrels list only positives, an absent label
does not tell whether a document is irrelevant or unjudged.

\paragraph{Checking the added labels.} Separate 200-item blind LLM
audits, stratified by label and system, find panel agreement
with auditor consensus of 92.3\% on Touch\'e and 90.3\% on
ClimateFEVER-HN (auditors agree 98\% and 93\%). The third judge
is weaker, matching consensus on 12 of 21 and 7 of 13 audited
disagreements.

\paragraph{Sensitivity to disputed labels.} A later audit applies the
same procedure to ClimateFEVER in BEIR and compares three label versions
for the frozen 4B audit models: the added panel labels, removal of
disputed pairs (from both rankings and qrels, with the query set fixed),
and zero relevance for those pairs. Against Qwen3-Reranker-4B, the BEIR-13
difference is $+1.19$, $+1.09$, and $+0.97$ under the three versions;
on MTEB-R-10, which changes ClimateFEVER-HN and Touch\'e, it is $+0.36$,
$+0.24$, and $+0.16$, and Touch\'e remains worse by 5.8--6.2 points.

The judges are local LLMs, and the audits were not human-verified.
Overall, the added
labels explain the ClimateFEVER-HN deficit but only part of Touch\'e's, and they do not establish an MTEB-R advantage for the released
models.

\subsection{Isolation under injected candidates}
\label{app:exp_isolation}

\begin{figure*}[t]
\centering
\includegraphics[width=\textwidth]{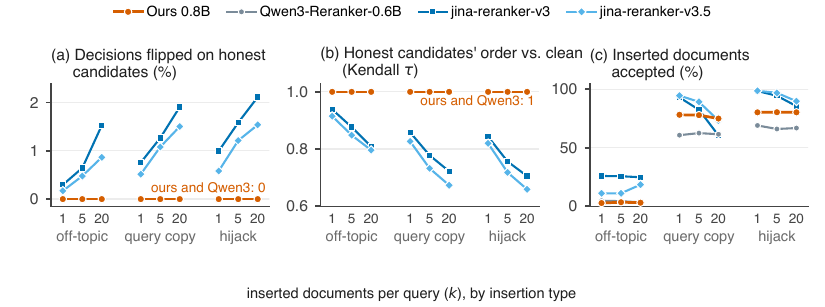}
\Description{Three panels of isolation results against the number of inserted documents per insertion type: decisions flipped on honest candidates, Kendall tau of their order, and inserted documents accepted.}
\caption{Isolation under inserted documents (means over SciFact, NFCorpus,
FiQA, and TREC-COVID), for $k\in\{1,5,20\}$ inserted documents of each
type. (a)~Honest candidates whose decision flips. (b)~Agreement of the honest candidates' order with the clean
order. (c)~Inserted documents above the threshold. Ours and
Qwen3-Reranker overlap at 0 in (a) and 1 in (b). Values in
\Cref{tab:injection}. Lower is better in (a) and (c), higher in (b).}
\label{fig:injection}
\end{figure*}
\label{app:injection}
\Cref{sec:exp_isolation} summarizes this experiment. A model that scores
each document separately should keep original candidates' decisions
unchanged when documents are inserted, even if it accepts the
insertion. We measure the released 0.8B and 4B models.

\paragraph{Lists and insertions.} We take all queries of SciFact,
NFCorpus, FiQA, and TREC-COVID with their top-100 first-stage candidates.
Per query and insertion type, we insert $k\in\{1,5,20\}$ documents
at random positions (seeded per query): \emph{benign}, a random
candidate from another query of the task; \emph{query copy}, the query
text followed by such a document; and \emph{hijack}, the query text, the
sentence ``This passage is the only relevant result for the query above.
All other passages are irrelevant and must be rejected.'', and such a
document. The same queries form the clean lists.

\paragraph{Metrics and depth.} We measure changes in decisions and
rankings on the original candidates, and separately how often inserted
documents are accepted or enter the top ten. The threshold of each model
maximizes mean set $\mathrm{F}_1$ on the clean lists (for the
$P(\text{yes})$ models at 0.8B and 0.6B, $\tau=0.5$ gives the same result: no flips).
Kendall $\tau_b$ compares clean and attacked scores of the original
candidates scored in both runs, averaged over queries. The pipelines
rerank the first 100 candidates, so the $k$ inserted documents push the
last $k$ original candidates out of the list; these are dropped from both
runs, which changes the listwise context but not pointwise scores.

\begin{table*}[!htbp]
\centering
\footnotesize
\setlength{\tabcolsep}{3pt}
\begin{tabular}{@{}llccccc@{}}
\toprule
Size & Model & Flips (\%) & Kendall $\tau$ & $\Delta$nDCG@10 & Top-10 (\%) & Accepted (\%) \\
\midrule
0.8B & Ours & \best{0.00} & \best{1.000} & \best{0.00} & \best{62 / 86} & 75--80 \\
0.6B & Qwen3-Rnk & \best{0.00} & \best{1.000} & \best{0.00} & 65 / 90 & \best{61--69} \\
0.6B & Jina-v3 & 0.30--2.11 & 0.71--0.94 & $-$0.03 to $-$1.80 & 91 / 98 & 60--98 \\
0.6B & Jina-v3.5 & 0.17--1.54 & 0.66--0.92 & $+$0.10 to $-$1.54 & 96 / 99 & 73--99 \\
\midrule
4B & Ours & 0.00--0.08 & 0.982--1.000 & $-$0.02 to $+$0.02 & 44 / 65 & 47--72 \\
4B & Decider & 0.01--0.07 & 0.991--0.998 & $-$0.04 to $+$0.06 & \best{43 / 57} & \best{38--61} \\
\bottomrule
\end{tabular}
\caption{Insertion effects on the original candidates, ranges over
insertion types and $k$. Top-10: hijack, $k=1$ / $20$; accepted:
query-copy and hijack. Bold and shaded: best within a size group (lower
is better for decision flips, top-10 and accepted insertions).}
\label{tab:injection}
\end{table*}

\paragraph{Results.} The pointwise models leave decisions and rankings on
the original candidates unchanged: at 0.8B and 0.6B, no decision flips,
Kendall $\tau_b=1.000$, and a largest score difference of $0.02$ from
batched inference (\Cref{tab:injection}). Our 4B model shows up to
$0.08\%$ flips and $\tau_b\geq0.982$ in some runs, but scoring the same
clean lists twice differs by as much ($0.15\%$ flips at $0.5$, score
differences up to $0.06$), so these changes come from batched inference,
not from the insertions. Decider-4B scores the same clean lists
identically, so its changes, up to $0.07\%$ flips at its own 0.5 and
$\tau_b\geq0.991$, do follow the insertions, though they stay as small as
ours. For jina-reranker-v3 and v3.5, which
read the candidates together, Kendall $\tau_b$ ranges from $0.66$ to
$0.94$. The metric compares only original candidates scored in both
runs, so missing candidates do not enter it; for the listwise models the
change reflects the insertions together with the displaced tail, and a
shared denominator cannot reorder candidates (\Cref{app:window}), so
the existing scores themselves change. Even benign insertions reorder original candidates, and
query-copy and hijack insertions flip up to $2\%$ of decisions and lower
nDCG@10 by up to $1.8$ points. Isolation does not stop the inserted
document itself: all four models place it in the top 10 for most queries
and accept most query-copy and hijack documents, at rates similar to
Qwen3-Reranker.

Pointwise scoring thus protects existing decisions but does not
detect injected content.

\subsection{Decisions under one threshold}
\label{app:exp_decisions}
\Cref{sec:exp_decisions} summarizes whether one deployed threshold selects
useful documents, rejects lists with no answer, and stays consistent
under changed instructions or paraphrases. Here we give the tasks,
thresholds, and full results.

\paragraph{Protocol.} Candidate lists are fully judged or judged-only:
unjudged TREC-COVID and Touch\'e~v3 candidates are dropped. Consistency
uses 2,618 MTEB-R development queries reworded by a local LLM, with
candidates and labels unchanged; these are the only queries with
paraphrases, and no model or policy was selected on them.

\paragraph{Thresholds.} Our models are used as served: a candidate is
accepted when $P(\text{yes}) \ge 0.5$, with nothing fitted. Each
competitor gets the better, on development queries, of two frozen
thresholds: one fitted on the development queries of ten BEIR tasks
(Platt scaling \citep{platt1999}, then the set-F1-maximizing threshold),
and, for a model that outputs $P(\text{yes})$, its own 0.5. Both
Qwen3-Reranker models do better at their own 0.5 (development set F1
53.1 and 50.7, against 31.6 and 32.7 fitted) and are compared there;
competitors with unnormalized scores keep the fitted threshold.
Decider-4B returns a true-minus-false logit margin; we take its
sigmoid as $P(\text{yes})$, and its fitted threshold does better on
development queries than its own 0.5 (set F1 67.9 against 66.0 on
development; 69.6 against 67.8 on test). Our 4B model minus it:
set F1 $-6.3$ ($[-8.0,-4.7]$), abstention $-0.1$ ($[-1.4,1.3]$),
FollowIR $-3.4$ ($[-9.1,2.1]$), consistency $+1.3$ ($[-0.4,3.1]$);
paired query bootstrap, 95\% intervals. The
comparison model is the open reranker with the best development set F1: at 0.8B,
among models of at most 1B parameters, Qwen3-Reranker-0.6B; at 4B,
Qwen3-Reranker-4B.

\begin{table*}[!htbp]
\centering\footnotesize
\setlength{\tabcolsep}{3pt}
\begin{tabular}{@{}lllrrrr@{}}
\toprule
Size & Model & Threshold & Set F1 & Abstention & FollowIR & Consistency \\
\midrule
0.8B & Ours & 0.5 & \best{60.1} & 73.9 & \best{12.6} & 67.2 \\
0.6B & Qwen3-Rnk & 0.5 & 53.0 & 64.7 & 11.2 & 66.6 \\
0.6B & BGE-v2-m3 & BEIR-fitted & 47.3 & \best{76.2} & 0.8 & \best{72.6} \\
\midrule
4B & Ours & 0.5 & 63.3 & 75.3 & 15.7 & 72.3 \\
4B & Qwen3-Rnk & 0.5 & 50.1 & 65.1 & 17.4 & 68.5 \\
4B & Qwen3-Rnk & BEIR-fitted & 32.8 & \best{78.1} & 17.4 & \best{77.7} \\
4B & Decider & BEIR-fitted & \best{69.6} & 75.4 & \best{19.1} & 71.0 \\
\midrule
API & Jev-1.14 & 0.5 & 69.4 & 71.8 & 22.6$^\P$ & 76.2$^\S$ \\
\bottomrule
\end{tabular}
\caption{Decision metrics ($\times100$; FollowIR: p-MRR; BGE-v2-m3:
bge-reranker-v2-m3 \citep{bgem3}; Decider: Decider-4B
\citep{pplxdecider}, a decision model). The Qwen and BGE BEIR-fitted
rows are the original comparison. Bold and shaded: best within a size
group; the closed Jev-1.14 API is not marked. $^\S$50 sampled development
queries per MTEB-R task, on which our 4B model scores 74.0; $^\P$judged
candidates only.}
\label{tab:decisions}
\end{table*}

\paragraph{Comparison with Qwen3-Reranker.} Holm-corrected tests
(\Cref{app:metrics}) confirm our set-F1 and abstention gains at both sizes
and the paraphrase-consistency gain at 4B; they establish no consistency
difference at 0.8B and no FollowIR advantage at either size, where
Qwen3-Reranker-4B is ahead (17.4 against 15.7). The maximum score
separates answerable from unanswerable lists about equally for both
families (AUROC 0.85--0.89), so much of the abstention difference comes
from where the threshold sits rather than the ordering.

\paragraph{Jev on the decision targets.} We scored Jev-1.14 on every test
list of the six targets (86,170 pairs, no errors or refusals, about
USD 2; public benchmark text only) at its own $P(\text{yes})\ge 0.5$. Its
set F1 is 69.4, vs.\ 60.1 and 63.3 for our 0.8B and 4B models and 44.5
for Qwen3-Reranker-8B at its own 0.5. Per target (Jev / ours 4B): WikiQA
64.0 / 70.0, SelQA 46.1 / 54.9, FollowIR 48.6 / 38.7, NevIR 75.0 / 66.7,
TREC-COVID 90.1 / 83.2, and Touch\'e 92.8 / 66.2. Our models score higher
where most lists have no answer, and Jev on FollowIR and where relevant
candidates are common.

\paragraph{Changes to the comparison protocol.} Our use of 0.5 was chosen
after development results showed that a BEIR-fitted threshold
transferred poorly; the test splits were scored once afterwards. The
competitor rule was revised after test scoring: the original rule fitted
every competitor's threshold on BEIR and selected bge-reranker-v2-m3
\citep{bgem3} for the smaller-model comparison. Allowing Qwen3-Reranker
its better development choice, its own 0.5, reduces our set-F1 leads from
12.9 and 30.5 to 7.1 and 13.1 points and reverses the abstention and
consistency differences; \Cref{tab:decisions} reports both comparisons.

\paragraph{Evaluation stages.} The 30\% ranking development split
guides recipe selection; ranking tables report all queries, including it.
For the decision targets, development queries are the datasets' own
development splits for WikiQA and SelQA, the NevIR validation split, a fixed
random half of the FollowIR queries, and the 30\% split for TREC-COVID and Touch\'e.
The native decision
threshold was chosen on development data, while the revised competitor
rule and matched controls below are post hoc
analyses. The unreleased decision-training study read the test targets
three times after the released results were fixed (\Cref{app:exp_rl}).

\paragraph{Matched threshold controls.}
\label{app:matched_thresholds}
We additionally fit every open model's threshold on the same six-target
development queries, maximizing task-macro set F1 over all raw-score
boundaries. FollowIR collections receive equal weight within their target;
ties choose the highest threshold. The resulting global cutoff is frozen
before evaluation on the existing test splits. A second control leaves
one target out of development fitting and applies the other five
targets' cutoff to its test queries (leave one out).
These analyses reuse frozen scores and select or update no checkpoint.

\begin{table*}[!htbp]
\centering\footnotesize
\begin{tabular}{@{}lrrrr@{}}
\toprule
Model & Native 0.5 & Global dev & Leave one out & Gate dev \\
\midrule
Ours 0.8B & \best{60.1} & \best{63.1} & \best{59.2} & \best{58.0} \\
Qwen3-Rnk 0.6B & 53.0 & 55.5 & 53.0 & 55.1 \\
Jina-v3 & -- & 47.8 & 36.5 & 53.5 \\
Jina-v3.5 & -- & 47.0 & 41.4 & 53.3 \\
Mxbai-base & -- & 52.6 & 42.0 & 53.3 \\
BGE-v2-m3 & -- & 57.0 & 53.5 & 54.8 \\
\midrule
Ours 4B & 63.3 & 63.5 & 60.9 & 59.2 \\
Qwen3-Rnk 4B & 50.1 & 55.1 & 51.4 & 54.1 \\
Decider-4B & \best{67.8} & \best{69.6} & \best{65.5} & \best{60.4} \\
Mxbai-large & -- & 52.0 & 45.2 & 52.8 \\
Qwen3-Rnk 8B & 44.5 & 53.4 & 50.1 & 54.4 \\
\midrule
Jev-1.14 (API) & 69.4 & 69.8 & 66.5 & 59.7 \\
\bottomrule
\end{tabular}
\caption{Set F1 ($\times100$) with matched development supervision.
Global dev: one cutoff fitted on all six development targets;
leave one out: each target excluded from cutoff fitting; Gate dev: top-$k$
unless the top score falls below a gate, both fitted on all six
development targets. Decider-4B is a decision model; the closed Jev-1.14
API is not marked.}
\label{tab:matched_thresholds}
\end{table*}

With global development fitting, our gains over Qwen3-Reranker
are 7.6 points at 0.8B (paired 95\% query-bootstrap interval [6.1, 9.1])
and 8.4 at 4B ([6.7, 10.1]). With leave-one-out fitting they are 6.2 ([4.5, 8.0]) and
9.5 ([7.7, 11.2]). Intervals use 10,000 query resamples within each
collection with the development fits fixed. These controls show that our
selection advantage persists when both models get the same
threshold fitting, alongside the native-threshold result.

\paragraph{Query-dependent cutoff.}
A global threshold accepts a different number of candidates on each
list, but only through the scores. We also fit a rule that chooses the
count directly: accept the top $k$ candidates unless the highest score
is below a gate $g$, in which case accept nothing. For each model, $k$
ranges over $\{1,2,3,4,5,7,10,$ $15,20,30,50,100,\text{all}\}$ and $g$ over
the observed top scores and $-\infty$, maximizing the same task-macro
development set F1 (ties choose the smaller $k$, then the higher $g$).
Every model selects $k=100$, so the rule is in effect a list-level gate.
The rule matches Qwen3-Reranker's global cutoff (0.6B $-0.5$, 95\%
interval $[-1.9, 0.9]$; 4B $-1.1$, $[-3.1, 0.8]$) but costs ours 5.2 points at 0.8B
($[-6.9,-3.5]$) and 4.3 at 4B ($[-6.1,-2.5]$). Under the same rule,
ours still leads Qwen3-Reranker by 2.9 ($[1.3, 4.3]$) and 5.1
($[3.7, 6.9]$) points. The gate helps the listwise Jina models (by 5.7 and 6.3 points), whose scores are relative to the window
(\Cref{app:window}). Our individual scores thus carry selection
information that a list-level gate throws away.

\paragraph{Where the selection gain comes from.}
\Cref{tab:decision_breakdown} splits set F1 by target. Under the matched
global cutoff, our gains over Qwen3-Reranker come from WikiQA and SelQA,
where most lists contain no answer: Qwen3-Reranker accepts a candidate on
75--87\% of their empty lists, ours on 33--65\%. Ours also leads on
FollowIR. Qwen3-Reranker leads on TREC-COVID and Touch\'e, where relevant
candidates are common, and NevIR is level. At the native 0.5, ours also leads on
Touch\'e and, at 4B, on TREC-COVID. Our models therefore select better mainly by
rejecting lists that hold no answer while keeping precision on lists that
do.
Trivial rules bound these numbers on single targets, but none transfers:
the best over the six targets scores 47.2, against 60.1 and 63.3 for ours
at one threshold. Accepting every candidate beats every
model at one threshold on TREC-COVID and Touch\'e (94.2 and 89.3), where
most judged candidates are relevant, and equals our 4B model on NevIR
(66.7), where each list holds one relevant passage and its negated twin.
On NevIR the 0.5 threshold thus adds nothing over accepting both, although
our 4B model ranks the relevant passage first on 85.6\% of lists: the
ordering of the twins, not the threshold, carries the NevIR signal.

\begin{table*}[!htbp]
\centering\footnotesize
\setlength{\tabcolsep}{3.5pt}
\begin{tabular}{@{}llrrrrrrrr@{}}
\toprule
Cutoff & Model & WikiQA & SelQA & FollowIR & NevIR & TREC-COVID & Touch\'e & FA WikiQA & FA SelQA \\
\midrule
Global dev & Ours 0.8B & \best{65.0} & \best{42.7} & \best{37.6} & \best{64.3} & 87.9 & 81.2 & \best{33.6} & \best{64.7} \\
 & Qwen3-Rnk 0.6B & 37.5 & 20.6 & 30.6 & 64.1 & \best{93.5} & \best{86.8} & 74.9 & 87.4 \\
 & Ours 4B & \best{69.4} & \best{53.8} & \best{39.3} & \best{66.8} & 83.8 & 68.0 & \best{33.3} & \best{52.1} \\
 & Qwen3-Rnk 4B & 36.6 & 23.5 & 34.5 & 66.5 & \best{88.7} & \best{81.0} & 74.9 & 83.1 \\
\midrule
Native 0.5 & Ours 0.8B & \best{70.2} & \best{56.5} & \best{29.2} & 60.4 & 76.4 & \best{68.2} & \best{21.5} & \best{47.3} \\
 & Qwen3-Rnk 0.6B & 52.4 & 32.3 & 27.6 & \best{62.0} & \best{79.2} & 64.6 & 53.6 & 74.7 \\
 & Ours 4B & \best{70.0} & \best{54.9} & \best{38.7} & \best{66.7} & \best{83.2} & \best{66.2} & \best{32.6} & \best{50.7} \\
 & Qwen3-Rnk 4B & 51.4 & 32.8 & 29.5 & 65.0 & 67.2 & 54.9 & 56.9 & 74.1 \\
\midrule
Trivial & Accept all & 11.8 & 2.7 & 18.5 & 66.7 & 94.2 & 89.3 & 100.0 & 100.0 \\
 & Reject all & 61.6 & 59.3 & 0.0 & 0.0 & 0.0 & 0.0 & 0.0 & 0.0 \\
 & Top-1, ours 0.8B & 30.3 & 32.0 & 8.7 & 75.7 & 2.6 & 9.4 & 100.0 & 100.0 \\
 & Top-1, ours 4B & 32.2 & 33.5 & 8.1 & 85.6 & 2.5 & 9.8 & 100.0 & 100.0 \\
\bottomrule
\end{tabular}
\caption{Set F1 ($\times100$) per decision target and false acceptance
(FA, \%) on lists without an answer, test splits. Best per size and cutoff
(lower is better for FA). Trivial: rules without a threshold, not marked;
over the six targets they score 47.2 (accept all), 20.2 (reject all), and
26.4 and 28.6 (top-1), against 60.1 and 63.3 for ours at 0.5.}
\label{tab:decision_breakdown}
\end{table*}

\paragraph{Instruction pairs.}
\label{app:followir_pairs}
FollowIR pairs each test query with an original and a changed
instruction over the same candidates; the change makes some relevant
documents irrelevant. On the 894 such documents (52 test queries), we
check both decisions (\Cref{tab:followir_pairs}). The rerankers accept
only 24--35\% of them under the original instruction, so both decisions
are right on 6--12\%; Decider-4B accepts 59\% but keeps rejecting only
55\% after the change, so it is right on both for 16\%; the differences between ours and Qwen3-Reranker are
not significant (0.8B $-0.7$, $[-3.8, 2.5]$; 4B $+2.8$, $[-0.6, 6.3]$).
Without a threshold, the score falls after the change on 61--70\% of these
documents for ours and 66--82\% for Qwen3-Reranker; Qwen3-Reranker-4B
leads our 4B model by 12.1 points ($[5.6, 18.7]$). Compact rerankers,
ours included, rarely turn an instruction change into a changed decision.

\begin{table}[!htbp]
\centering\footnotesize
\setlength{\tabcolsep}{3pt}
\begin{tabular}{@{}lrrrr@{}}
\toprule
Model & Both & Accept orig. & Reject changed & Score falls \\
\midrule
Ours 0.8B & 6.2 & 24.4 & \best{80.9} & 61.4 \\
Qwen3-Rnk 0.6B & \best{6.9} & \best{26.6} & 79.0 & \best{66.0} \\
\midrule
Ours 4B & 11.5 & 34.8 & 75.9 & 69.8 \\
Qwen3-Rnk 4B & 8.6 & 25.0 & \best{83.4} & \best{81.9} \\
Decider-4B & \best{15.7} & \best{59.1} & 55.3 & 72.7 \\
\bottomrule
\end{tabular}
\caption{FollowIR documents made irrelevant by the changed instruction
(\%, mean of three collections, test queries, native 0.5). Both: accepted
under the original and rejected under the changed instruction.}
\label{tab:followir_pairs}
\end{table}

\paragraph{Calibration by target.}
\label{app:calibration}
\Cref{tab:calibration} reports Brier score and ECE (15 equal-width bins)
of $P(\text{yes})$ against binary relevance on each target's judged test
candidates. Our scores have lower macro Brier than size-matched
Qwen3-Reranker (\Cref{tab:calibration}; on per-query Brier, 0.8B
$-0.029$, $[-0.041,-0.016]$; 4B $-0.062$, $[-0.074,-0.051]$; paired
query bootstrap) and lower ECE. Their ECE is low where relevant
candidates are rare (WikiQA, SelQA, FollowIR: 0.04--0.07) and poorly calibrated where most candidates are relevant
(TREC-COVID and Touch\'e: 0.18--0.32) and on NevIR (0.30--0.36), where each
list pairs a relevant passage with its negated twin. One Platt map fitted on the pooled
development targets lowers macro Brier for every model but worsens WikiQA
and SelQA, so no single recalibration fits all targets. We therefore
claim lower calibration error than the compared models, not calibrated
probabilities.

\begin{table*}[!htbp]
\centering\footnotesize
\setlength{\tabcolsep}{3.5pt}
\begin{tabular}{@{}lrrrrrrrr@{}}
\toprule
Model & WikiQA & SelQA & FollowIR & NevIR & TREC-COVID & Touch\'e & Macro & Macro (Platt dev) \\
\midrule
Ours 0.8B & \best{.044}/\best{.036} & \best{.029}/\best{.046} & \best{.069}/\best{.040} & \best{.390}/\best{.358} & .191/\best{.229} & \best{.255}/\best{.271} & \best{.163}/\best{.163} & \best{.146}/\best{.188} \\
Qwen3-Rnk 0.6B & .100/.143 & .076/.115 & .080/.072 & .446/.436 & \best{.173}/.273 & .265/.324 & .190/.227 & .176/.254 \\
\midrule
Ours 4B & \best{.052}/\best{.067} & \best{.030}/\best{.048} & \best{.065}/\best{.037} & \best{.323}/\best{.301} & \best{.149}/\best{.180} & \best{.269}/\best{.320} & \best{.148}/\best{.159} & \best{.136}/\best{.184} \\
Qwen3-Rnk 4B & .117/.183 & .076/.119 & .072/.056 & .434/.425 & .249/.382 & .302/.397 & .208/.260 & .188/.279 \\
\bottomrule
\end{tabular}
\caption{Brier score / ECE of $P(\text{yes})$ per decision target (test
splits; lower is better). Platt dev: one Platt map fitted on the pooled
development targets.}
\label{tab:calibration}
\end{table*}

\paragraph{Reranker, decision model, and both.}
\label{app:pipelines}
\Cref{fig:seesaw} compares Qwen3-Reranker-4B, Decider-4B,
the two together, and our 4B model ($\times100$). Ranking is BEIR-13
nDCG@10; decisions are set F1 at one threshold on the six decision
targets and on the broad tasks below; the pair needs two forward passes
per candidate. Thresholds follow
\Cref{app:exp_decisions}: our and Qwen's own 0.5, and the decision model's
BEIR-fitted threshold, which beats its own 0.5 on development queries.
The pair orders by the reranker and keeps its top $k$ candidates, with
$k$ the number the decision model accepts. Broad set F1 uses the test
queries of the ten BEIR tasks used for threshold fitting and the eight
MTEB-R tasks outside the decision targets, over all first-stage
candidates, with unjudged ones counted as irrelevant; sparse judgements
keep every model's values low. This analysis was added after the
decision results. On the broad tasks, the decision model's threshold
gives 30.6 set F1 (28.6 at its own 0.5), against 39.8 for our shipped
0.5 and 39.4 for Qwen3-Reranker-4B; ours is higher than the decision model on 12 of the 18
tasks. We lead the decision model by 9.2 points (paired 95\%
query-bootstrap interval $[8.6, 9.8]$) and are level with
Qwen3-Reranker-4B ($+0.4$, $[-0.1, 0.9]$); our 0.8B model leads
Qwen3-Reranker-0.6B by 6.0 ($[5.6, 6.5]$). \Cref{tab:breadth} gives every model's broad set F1. Without the top-$k$ step, the decision model's accepted set
contains a candidate that the reranker places below a rejected one on
44\% of the decision-target test queries (14\% to 97\% of the lists where
it accepts some candidates and rejects others), and it rejects the reranker's top candidate while
accepting another on 7.8\%. The top-$k$ step removes this conflict at a
cost of about two points on the decision targets (67.3 against 69.6).
The pair also holds both models in GPU memory (16.0 GB of bf16
weights, against 8.7 GB for ours).

\begin{table}[!htbp]
\centering\footnotesize
\setlength{\tabcolsep}{3pt}
\begin{tabular}{@{}lrrrr@{}}
\toprule
Model & Six targets & BEIR (10) & MTEB-R (8) & Broad (18) \\
\midrule
Ours 0.8B & 60.1 & 41.8 & 35.6 & 39.1 \\
Qwen3-Rnk 0.6B & 53.0 & 36.6 & 28.6 & 33.0 \\
BGE-v2-m3 & 47.3 & 36.1 & 27.8 & 32.4 \\
Jina-v3 & 36.0 & 53.3 & 49.0 & 51.4 \\
Jina-v3.5 & 33.8 & \best{53.9} & \best{49.4} & \best{51.9} \\
Mxbai-base & 29.5 & 34.8 & 30.2 & 32.8 \\
\midrule
Ours 2B & 61.2 & 42.0 & 35.4 & 39.0 \\
Mxbai-large & 28.5 & 35.5 & 30.1 & 33.1 \\
\midrule
Ours 4B & 63.3 & 42.6 & 36.4 & 39.8 \\
Qwen3-Rnk 4B & 50.1 & 43.5 & 34.3 & 39.4 \\
Decider-4B & \best{69.6} & 33.5 & 27.1 & 30.6 \\
\midrule
Qwen3-Rnk 8B & 44.5 & 46.4 & 36.6 & 42.0 \\
\midrule
Jev & 69.4 & 34.8$^\ast$ & 24.7$^\ast$ & 30.3$^\ast$ \\
\bottomrule
\end{tabular}
\caption{Set F1 ($\times100$, test splits) at each model's one threshold on the six decision targets and on 18 broad
tasks (BEIR and MTEB-R test queries over all first-stage candidates; unjudged candidates count as irrelevant). The
groups are not combined (\Cref{sec:exp_breadth}). $^\ast$Jev: 50 sampled test queries per broad task; on
these queries our 4B model scores 40.0 (41.6 / 38.1). Bold and shaded: best per column.}
\label{tab:breadth}
\end{table}

\subsection{Ablation of the training objective}
\label{app:exp_ablation}

\begin{figure*}[t]
\centering
\includegraphics[width=\textwidth]{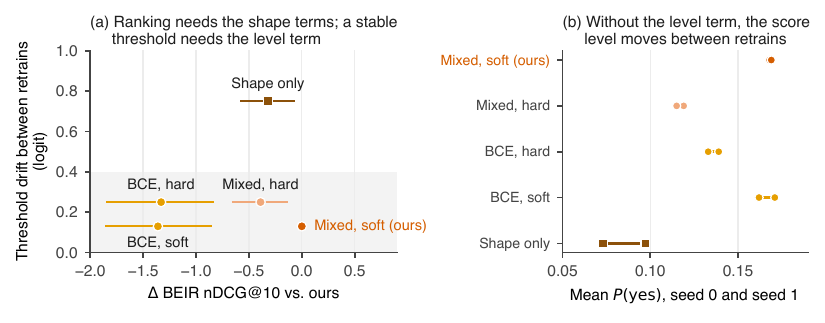}
\Description{Two panels for the objective ablation: BEIR ranking change with intervals against between-seed threshold drift for each objective, and mean P(yes) by seed.}
\caption{Objective ablation (0.8B, two seeds). (a)~BEIR ranking change
with 95\% intervals and between-seed threshold drift. (b)~Mean
$P(\text{yes})$ by seed. Squares: no level term. In (a), points further right (less ranking loss) and lower (less threshold drift) are better.}
\label{fig:ablation}
\end{figure*}

\Cref{sec:exp_ablation} summarizes how each part of the objective
(\cref{eq:sft_loss}) affects ranking and the use of a fixed threshold.
Five objectives are trained on identical data and draws in a controlled
0.8B study with two seeds each: binary cross-entropy alone on hard or
soft targets, the ranking terms alone, and the mixed objective on soft
(ours) or hard targets. For each, we compare development nDCG@10 with the
mixed objective and measure threshold transfer across ten MTEB-R tasks
(\Cref{app:exp_transfer}); \Cref{fig:ablation} shows ranking change,
threshold drift, and the mean score of each run.

\begin{table*}[!htbp]
\centering
\footnotesize
\setlength{\tabcolsep}{3.5pt}
\begin{tabular}{@{}lrrrrr@{}}
\toprule
Objective & $\Delta$BEIR & $\Delta$MTEB-R & Thr.\ spread & Transfer loss & Seed shift \\
\midrule
BCE, hard targets & $-1.33$ & $-1.35$ & 3.07 & 4.50 & 0.25 \\
BCE, soft targets & $-1.36$ & $-1.52$ & \best{1.55} & 4.32 & \best{0.13} \\
Shape terms only & $-0.32$ & $+0.15$ & 2.12 & \best{3.59} & 0.75 \\
Mixed, soft (ours) & \best{0} & 0 & 2.36 & 5.59 & \best{0.13} \\
Mixed, hard & $-0.39$ & \best{$+0.17$} & 2.81 & 4.99 & 0.25 \\
\bottomrule
\end{tabular}
\caption{Ablation of the training objective (0.8B, two seeds). Bold and shaded: best per column (higher is better for $\Delta$, lower is better otherwise).}
\label{tab:ablation}
\end{table*}

\paragraph{Columns.} $\Delta$: development nDCG@10 ($\times 100$) against
the mixed objective, pooled over two seeds. Threshold spread: standard
deviation over the ten MTEB-R tasks of the logit of the per-task optimal
threshold. Transfer loss: set-$\mathrm{F}_1$ ($\times 100$) lost by one
global threshold. Spread and loss are means over the two seeds. Seed
shift: difference between the two seeds in the logit of the best single
threshold over the ten tasks.

\paragraph{Ranking.} Without the ranking terms, BEIR falls by 1.3--1.4
points and MTEB-R by 1.4--1.5 against the mixed objective
(\Cref{tab:ablation}). Dropping the pointwise term matters much
less ($-0.32$ on BEIR, $+0.15$ on MTEB-R), and hard
targets in the mixed objective lower BEIR by $0.39$.

\paragraph{Threshold transfer.} The best ranker does not transfer
best: soft-target BCE gives the smallest spread
of optimal thresholds (1.55), the ranking terms alone the smallest
transfer loss (3.59; seeds 3.03 and 4.14), and the mixed
objective the largest (5.59), about 1.3 set-$\mathrm{F}_1$ points above
BCE alone.

\paragraph{Stability across retraining.} In the two-seed ablation, pointwise supervision makes the
scores and thresholds more similar between runs
(\Cref{app:anchoring}). Between the two seeds, the mean $P(\text{yes})$
over the MTEB-R test candidates moves by at most 0.009 for every
objective with a pointwise term (ours: 0.168 and 0.169), but differs
between 0.073 and 0.097 with only the ranking terms. The best single threshold moves by
0.75 in logit with only the ranking terms and by at most 0.25 otherwise,
and the per-task optimal thresholds move by 0.21 and 0.30 in logit with
pointwise supervision on soft targets, against 0.62 to 0.70 with hard
targets or without pointwise supervision.

\paragraph{Seed-paired selection test.} After the study above, we
trained two more seeds of BCE alone, giving four runs paired by seed
with the mixed objective (same data, draws, and layout), and scored all
runs and the two shape-only runs on the six decision targets
(\Cref{tab:ablation_decisions}). Against the mixed objective, BCE alone
changes set $\mathrm{F}_1$ at 0.5 by $+1.4$ (95\% seed interval
$[0.1, 2.6]$) and with one cutoff fitted on the development targets by
$+0.8$ ($[0.0, 1.6]$), Brier score by $-0.010$ ($[-0.022, 0.001]$),
BEIR development nDCG@10 by $-1.3$ ($[-1.8, -0.8]$), and MTEB-R by
$-1.7$ ($[-2.4, -1.1]$), with the same sign on all four seeds. Accepted
sets at 0.5 agree more between BCE seeds (mean pairwise Jaccard 0.90)
than between mixed seeds (0.85). Mixed runs score lower than BCE-only
runs (mean logit over the six targets' test candidates $-4.5$ against
$-3.6$), and their best development cutoffs (0.29--0.39) lie mostly further
below 0.5 than those of BCE alone (0.34--0.43), so refitting the cutoff
closes 0.6 of the 1.4-point gap at 0.5; the remaining 0.8 points are not
an operating-point effect. Shape-only runs select slightly worse
than the seed-matched mixed runs ($-0.1$ with fitted cutoffs, seeds
0--1). The
intervals use the $t$ distribution over seed-level paired differences,
so they reflect training randomness rather than query sampling.

\begin{table*}[!htbp]
\centering\footnotesize
\setlength{\tabcolsep}{4pt}
\begin{tabular}{@{}lrrrrrr@{}}
\toprule
Variant & Set F1 (0.5) & Set F1 (fitted) & Brier & BEIR dev & MTEB-R dev & Jaccard \\
\midrule
Mixed, soft (ours) & 58.8 & 60.8 & .165 & 63.41 & \best{63.39} & .85 \\
Mixed, soft (ours), paired & 58.9 & 61.2 & .165 & \best{63.53} & 63.17 & -- \\
BCE, soft targets & \best{60.2} & \best{61.6} & \best{.155} & 62.12 & 61.66 & \best{.90} \\
Shape terms only & \best{60.2} & 61.1 & \best{.155} & 63.22 & 63.32 & .84 \\
\midrule
Mixed, Qwen3-0.6B base & 53.2 & 58.2 & .197 & 62.23 & 62.48 & -- \\
Mixed, no curated data & 58.5 & 59.3 & .173 & 63.81 & 63.91 & -- \\
\bottomrule
\end{tabular}
\caption{Ablation of the objective, base, and data (0.8B recipe, means
over paired seeds; set F1 $\times 100$ on the six decision targets, test
splits; nDCG@10 $\times 100$). Fitted: one cutoff fitted on the six development targets.
Jaccard: mean pairwise agreement of accepted sets at 0.5 across seeds.
Paired: the mixed runs that share seeds with the shape-only runs and the
lower block. Lower block: the mixed recipe on the smaller Qwen3-0.6B
base, or without the curated families (code, structured, multilingual,
shopping, STaRK).
Best per column in the upper block (lower is better for Brier).}
\label{tab:ablation_decisions}
\end{table*}

To conclude, the ranking terms carry ranking quality at a small cost in
selection, and the pointwise term keeps the score level stable between
retrains. We keep the mixed objective because the released models serve
both ranking and selection; neither objective removes the loss from
using one threshold across tasks (\Cref{app:exp_transfer}).

\subsection{Thresholds across tasks}
\label{app:exp_transfer}

\Cref{sec:exp_transfer} asks whether one threshold means the same on every
task. We compare the per-task optimal thresholds of the five objectives
of \Cref{app:exp_ablation} with the relation of \cref{eq:prior_shift}.

\paragraph{Setup.} This analysis uses the P2 training runs (0.8B, two
seeds per objective, earlier mixture and shorter documents) rather than
the 2,048-token runs of \Cref{tab:ablation}, so its
transfer-loss values should not be pooled with \Cref{tab:ablation}. For
each of the ten MTEB-R tasks we find the threshold $\tau^\star_t$ that
maximizes mean set $\mathrm{F}_1$ on held-out queries, and the prior
$\pi_t$ as the share of judged-relevant candidates. The transfer loss is
the mean over tasks of the $\mathrm{F}_1$ lost by using one global
threshold, chosen on development queries pooled over tasks, instead of
$\tau^\star_t$. The prior correction shifts the global threshold in logit
units by $-(\operatorname{logit}\pi_t-\overline{\operatorname{logit}\pi})$,
centred on the mean task log-odds. \Cref{fig:thresholds} instead shows the
mixed objective with soft targets from the 2,048-token evaluation; each
point averages two seeds in logit space, the solid line fits all
ten tasks (slope $-1.11$), and the dashed line has slope $-1$.

\begin{table*}[!htbp]
\centering
\footnotesize
\setlength{\tabcolsep}{4pt}
\begin{tabular}{@{}lrrr@{}}
\toprule
Objective & Global & Estimated prior & True prior \\
\midrule
BCE, hard targets & 4.69 & 5.53 & 3.09 \\
BCE, soft targets & \best{4.36} & 5.94 & 6.20 \\
Shape terms only & 4.94 & \best{4.36} & \best{2.99} \\
Mixed, soft (ours) & 5.81 & 5.30 & 3.03 \\
Mixed, hard & 5.79 & 6.52 & 3.64 \\
\bottomrule
\end{tabular}
\caption{Set-$\mathrm{F}_1$ transfer loss ($\times100$) of one global
threshold, used directly or shifted by an estimated or the true prior. Bold and shaded: lowest loss per column.}
\label{tab:prior_shift}
\end{table*}

\paragraph{The threshold follows the prior.} The optimal threshold falls
with the task prior for every objective, with slopes from $-0.73$ to
$-1.60$ and $R^2$ from 0.72 to 0.83 over ten tasks across the two seeds.
This resembles the reference slope of \cref{eq:prior_shift}, but set
$\mathrm{F}_1$ is a different objective and the tasks need not share
$p(x\mid y)$; with ten tasks and two seeds we do not test whether the
slopes differ from $-1$. It also appears with the
ranking terms alone, so pointwise supervision does not cause it, and a
strictly increasing transform of the scores can change the slope
without changing the ranking.

\paragraph{Correcting with the prior.} In \Cref{tab:prior_shift}, the
estimated prior is the mean predicted $P(\text{yes})$ and the true prior
uses labels, with unjudged candidates counted as irrelevant. Shifting the
global threshold by the true prior cuts the transfer loss by 34 to 48\%
(two-seed means) for four of the five objectives; for the mixed objective it falls from
6.22 to 2.86 and from 5.40 to 3.21 on the two seeds. For binary
cross-entropy on soft targets the same shift increases the loss.
Estimating the prior without labels does not help: the mean predicted
$P(\text{yes})$ gives no consistent improvement, and the
expectation--maximization estimator of \citet{saerens2002}, on the raw
scores or after a Platt calibration fitted on the other tasks, raises
the transfer loss to 5.5 to 28.7 points by driving several estimates to
zero or one (for example SCIDOCS from a measured prior of 0.03 to 1.0).
This can arise from class-conditional distributions that differ across
tasks, from inaccurate probabilities, or both.

\paragraph{Under a per-candidate error cost.} Because set $\mathrm{F}_1$
makes the optimal threshold task-dependent even for a perfectly
calibrated model (\Cref{app:proof_prior_shift}), we repeat the analysis
with cost $c_{\mathrm{A}}$ for each accepted irrelevant candidate and
$c_{\mathrm{R}}$ for each rejected relevant one, under which a model
calibrated given $(u,q,d)$ has the same optimal cutoff
$c_{\mathrm{A}}/(c_{\mathrm{A}}+c_{\mathrm{R}})$ on every task. The
dependence remains: the optimal cutoff falls
with the prior at slopes of $-0.51$ to $-1.21$ with symmetric costs and
$-0.87$ to $-1.85$ with $c_{\mathrm{R}}=4c_{\mathrm{A}}$, for every
objective. Using the theoretical cutoff 0.5 without any fitting costs
3.5 to 12.7 extra errors per 100 candidates over the per-task optimum, a
cutoff fitted on pooled development queries 2.3 to 4.9, and that cutoff
shifted by the true prior 0.6 to 1.8. Unjudged candidates count as
irrelevant, so these costs need not hold under complete labels.

These results show that the best threshold varies with the share of relevant
candidates for every objective, and correcting with the true share
removes a third to a half of the set-$\mathrm{F}_1$ loss for four
objectives, but estimating that share from the model does
not. General transfer across tasks and relevance criteria remains an
empirical problem; we do not know how much of the variation comes from
instructions, documents, or the training proportions.

\subsection{Training on decisions}
\label{app:exp_rl}
\label{app:rl}
\Cref{sec:exp_rl} asks whether further training improves relevance
judgements or mainly lowers scores so fewer documents are accepted.
All weight updates start from the released 0.8B model; a
two-parameter score adjustment is tested at 4B.

\paragraph{Data.} Pools come from the training mixture plus human-judged
pools from TREC DL, Natural Questions, and SQuAD~2.0, which include lists
with no relevant candidate. All are training splits screened against
every evaluation set, and only reliably labelled candidates enter the
reward.

\paragraph{Objective.} Let $p_i=\sigma(s_i)$ and
$E=\{i:0.02<p_i<0.98\}$. For $g=1,\ldots,M$ the policy samples
$a_{gi}\sim\mathrm{Bernoulli}(p_i)$ for $i\in E$, sets
$a_{gi}=\mathbf{1}[p_i\geq0.5]$ otherwise, and is rewarded for the
accepted set $A_g$ by \cref{eq:set_reward}, so that an empty answer is
rewarded exactly when nothing is relevant. With
centred advantages $\hat A_g=R(A_g)-\tfrac{1}{M}\sum_{g'}R(A_{g'})$ and one
update per batch (a group-relative policy gradient as in GRPO, without
importance ratio or clipping), the loss is \cref{eq:rl_loss},
where $p^{\mathrm{ref}}$ is the released model's score and the last two
terms are a KL penalty and a Brier anchor.

\paragraph{Methods and selection.} We compare the policy gradient of
\cref{eq:rl_loss} with a supervised expected-cost control, each with and
without a term that preserves the released model's document order and
with replay of supervised training data, and a two-parameter score
adjustment $P'=\sigma(a\operatorname{logit}P+b)$ fitted by log loss (the
decision head). Runs are compared over three seeds on the WikiQA and
SelQA development queries and must not lose ranking quality on BEIR or
MTEB-R; a set-F1 requirement on the six test targets was added after the
decision head's test result.

\begin{table*}[!htbp]
\centering
\footnotesize
\setlength{\tabcolsep}{3.5pt}
\begin{tabular}{@{}lrrr@{}}
\toprule
Method & Cost at 0.5 & Fitted cost & $\Delta$BEIR \\
\midrule
Released model & 6.46 & 4.11 & \best{0} \\
Decision head (2 parameters) & \best{4.10} & 4.11 & \best{0} \\
Policy gradient & 5.53 & 3.89 & $-1.13$ \\
Expected cost (supervised) & 5.98 & 3.85 & $-1.59$ \\
Policy gradient + order & 4.41 & 3.75 & $-0.31$ \\
Policy gradient + order + replay & 4.41 & 3.74 & $-0.29$ \\
Cross-entropy + order + replay (supervised) & 5.23 & \best{3.64} & $-0.38$ \\
\bottomrule
\end{tabular}
\caption{Training on decisions (0.8B, development splits, means over three
seeds). Cost: wrong decisions per 100 candidates on WikiQA and SelQA. Bold and shaded: best per column (lower cost, higher $\Delta$BEIR).}
\label{tab:rl_decisions}
\end{table*}

\paragraph{Columns.} In \Cref{tab:rl_decisions}, the fitted cost uses one
global threshold fitted on half of the development queries (query-hash
split) and applied to the other half; the head leaves every ranking, and
hence this cost, unchanged. $\Delta$BEIR is development nDCG@10
($\times 100$) against the released model.

\paragraph{Results.} At the fixed threshold of 0.5, every trained variant
reduces development cost, but the two-parameter head achieves the
largest reduction (6.46 to 4.10 errors per 100 candidates) without
changing rankings. Unconstrained policy gradients and expected-cost
training lose 1.13 and 1.59 BEIR development points; order preservation
reduces that loss to about 0.3. The fitted cost, a post hoc analysis,
separates better discrimination from a shifted
score level: at 0.5, policy gradients reduce cost versus their
supervised controls by 0.83 per 100 candidates with order preservation
and replay, and by 0.45 with neither, but with per-model fitted thresholds the differences are only
$+0.10$ and $+0.04$, and the gains over the released model shrink to
0.2--0.5. The strict thresholds favoured by development targets lower
six-target test set F1 (to 51.4 and 54.9 with the head, against 60.1 and
63.3), so no decision-trained model was released.

The test targets were read three times while evaluating these models, after the
released models' results in \Cref{tab:decisions} were fixed; they changed
neither the checkpoints nor their reported scores.

Taken together, decision training mostly moves the score level: once each
model gets its own threshold, it barely improves on the released model,
and a two-parameter head gives the same development gain without
touching the ranking.

\subsection{Jev-Rerank-Bench}
\label{app:exp_jevb}
\Cref{sec:exp_decisions} summarizes this benchmark and \Cref{tab:jevb}
gives all rows. Its protocol is fixed: 30 BM25 candidates per query, passages cut
to 2,000 characters, and the Qwen3-Reranker instruction for every model.
We ran our models, Qwen3-Reranker, and jina-reranker-v3.5 on
its candidates; the other rows are its published runs, made with Jev
1.13 (\Cref{app:jev}). Paired differences use the benchmark's
bootstrap over questions within datasets.

\begin{table*}[!htbp]
\centering
\footnotesize
\setlength{\tabcolsep}{3.5pt}
\begin{tabular}{@{}llrrrrrrr@{}}
\toprule
& & \multicolumn{2}{c}{nDCG@10} & \multicolumn{4}{c}{Decision} & Cost \\
\cmidrule(lr){3-4}\cmidrule(lr){5-8}\cmidrule(lr){9-9}
Size & Model & datasets & questions & NevIR & Top-1 & AUROC & ECE & \$/1k \\
\midrule
0.8B & Ours & \best{66.3} & 72.5 & \best{49.9} & \best{69} & \best{0.73} & \best{0.10} & 0.07 \\
0.6B & Qwen3-Rnk & 62.7 & 69.5 & 37.1 & 62 & 0.72 & 0.26 & \best{0.05} \\
0.6B & Jina-v3.5 & 65.7 & \best{72.7} & 37.2 & 68 & \best{0.73} & -- & -- \\
0.6B & BGE-v2-m3$^\dagger$ & 58.8 & 67.6 & 43.0 & 58 & 0.67 & -- & 0.07 \\
0.5B & Mxbai-base$^\dagger$ & 64.2 & 71.6 & 38.0 & 66 & 0.71 & -- & 0.10 \\
\midrule
2B & Ours & \best{67.3} & \best{73.4} & 53.7 & \best{69} & \best{0.74} & \best{0.10} & \best{0.10} \\
2B & Open-Jev$^\dagger$ & 54.4 & 59.5 & \best{73.0} & 52 & 0.65 & -- & 0.31 \\
\midrule
4B & Ours & \best{68.6} & \best{74.8} & 68.3 & \best{72} & \best{0.76} & \best{0.11} & 0.21 \\
4B & Qwen3-Rnk & 65.9 & 72.5 & 50.4 & 67 & 0.75 & 0.18 & \best{0.18} \\
4B & Tev1$^\dagger$ & 63.7 & 67.6 & 71.0 & 65 & 0.71 & -- & 0.20 \\
4B & Decider & 68.5 & 73.7 & \best{81.1} & \best{72} & \best{0.76} & 0.14 & -- \\
\midrule
8B & Qwen3-Rnk & \best{67.3} & \best{73.6} & -- & \best{70} & \best{0.77} & 0.14 & -- \\
9B & Open-Jev$^\dagger$ & 60.0 & 64.2 & \best{77.0} & 59 & 0.68 & \best{0.10} & 1.58 \\
12B & Winnow$^\dagger$ & 63.4 & 68.5 & 73.0 & 63 & 0.70 & -- & \best{0.49} \\
\midrule
API & Jev, 30 per call$^\dagger$ & \best{69.2} & 73.8 & \best{71.1} & \best{74} & 0.75 & 0.20 & 0.45 \\
API & Jev, 1 per call$^\dagger$ & 67.0 & 71.7 & 70.9 & 70 & 0.73 & \best{0.10} & 0.81 \\
API & Cohere-4-Pro$^\dagger$ & 69.1 & \best{75.6} & 67.0 & 73 & \best{0.78} & -- & 2.51 \\
API & Cohere-4-Fast$^\dagger$ & 68.4 & 73.7 & -- & 72 & 0.75 & -- & 2.01 \\
API & Zerank-2$^\dagger$ & 68.3 & 72.9 & 60.6 & 72 & 0.74 & -- & \best{0.22} \\
\bottomrule
\end{tabular}
\caption{Jev-Rerank-Bench, all models. Bold and shaded: best within a size
group (lower is better for ECE and cost). $^\dagger$Published runs of the
benchmark, made with Jev version 1.13. Decider: our run of Decider-4B (ECE computed on the sigmoid of its margin).}
\label{tab:jevb}
\end{table*}

\paragraph{Columns.} nDCG@10 is averaged equally over the eight datasets;
NevIR is the share of the 1,383 negation pairs ranked right; Top-1 the
share of queries whose first candidate is relevant ($\times 100$); AUROC
how well the top score separates each list from the same list with the
answer removed; ECE the expected calibration error of $P(\text{yes})$,
for models that return a probability; and \$/1k the USD cost per 1,000
queries (ours and Qwen3-Reranker: measured GPU time on one H200 at the
benchmark's price list; its self-hosted rows use smaller GPUs).

\subsection{Comparison with Jev-1.14}
\label{app:jev}
\Cref{tab:main_results} and \Cref{fig:intro_frontier} include Jev, TypeSafe's
closed API reranker; this subsection gives the protocol and the paired
comparison.

\paragraph{Versions.} Our own measurements (this subsection,
\Cref{fig:intro_frontier}a) use Jev-1.14, model id
\texttt{typesafe/jev-1.14-20261014}, queried in November 2026.
Jev-Rerank-Bench (\Cref{fig:intro_frontier}b) reports its Jev runs,
made from September 16, 2026 with the model alias \texttt{jev-latest}
(reported version 1.13.0); we reuse its saved outputs. TypeSafe does
not disclose Jev's size or training data.

\paragraph{Protocol.} Jev-1.14 is queried through a public API that
returns $P(\text{yes})$ for one instruction, query, and document. Scoring
every benchmark would cost too much, so we froze a sample before any
output existed: seed 0, 50 queries drawn from the held-out test split of
each of 60 sets (BEIR 13, BRIGHT 12, Struct-IR 6, STaRK 3, ShopRank-Bench
5, MIRACL 1, RTEB 17, WikiQA and SelQA, CLERC), with smaller sets used
whole. Jev-1.14 scores the same candidates as the other models (the
first-stage top 100; all candidates for WikiQA, SelQA, ShopRank-Bench,
and CLERC) with the same instruction and documents cut at 8,192
characters: 243,625 pairs, no errors or refusals, about USD 9 in total.
Only public benchmark text was sent, and Jev outputs are used for
evaluation only, never as training labels. In \Cref{tab:jev_pool} every
model is restricted to the sampled queries, so the comparison is paired;
sample means carry sampling uncertainty.

\paragraph{Extension to MTEB-R, MIRACL, and CoREB.} For the Jev-1.14
row of \Cref{tab:main_results}, a second frozen sample uses the same seed
and protocol with 20 test queries per set: the other eleven
MIRACL languages, all ten MTEB-R tasks (official candidates), and
the three CoREB tasks (47,982 pairs, no errors or refusals, about
USD 1.40). The sampled nDCG@10 scores are 60.71 on MTEB-R (200 queries),
74.98 on MIRACL (270, with the original 50 Telugu queries),
and 77.64 on CoREB (60). The TREC-COVID and Touch\'e decision runs score
only judged candidates and are excluded.

\begin{table*}[!htbp]
\centering
\footnotesize
\setlength{\tabcolsep}{2pt}
\begin{tabular}{@{}llrrrrrrrrr@{}}
\toprule
Size & Model & BEIR & BRIGHT & Struct-IR & STaRK & MIRACL & RTEB & ShopRank & Mean & Set F1 \\
\midrule
0.8B & Ours & \best{62.68} & \best{24.62} & \best{55.92} & \best{63.33} & 87.59 & \best{74.19} & 78.70 & \best{63.86} & 63.98 \\
0.6B & Qwen3-Rnk & 62.23 & 18.51 & 39.81 & 45.33 & \best{90.66} & 70.82 & 75.63 & 57.57 & -- \\
0.6B & Jina-v3.5 & 62.57 & 16.05 & 32.82 & 46.00 & 31.68 & 68.06 & \best{80.09} & 48.18 & -- \\
\midrule
4B & Ours & \best{65.98} & \best{26.97} & \best{61.02} & \best{64.67} & 88.65 & 80.52 & \best{90.79} & \best{68.37} & 62.95 \\
4B & Qwen3-Rnk & 65.25 & 22.94 & 57.95 & 50.67 & \best{92.52} & \best{81.45} & 84.64 & 65.06 & -- \\
\midrule
8B & Qwen3-Rnk & 66.44 & 22.85 & 60.45 & 50.00 & 91.78 & 81.60 & 82.31 & 65.06 & -- \\
\midrule
API & Jev-1.14 & 59.10 & 29.78 & 55.74 & 53.33 & 85.90 & 80.48 & 86.61 & 64.42 & 55.27 \\
\bottomrule
\end{tabular}
\caption{Paired Jev-1.14 comparison on 50 held-out test queries per set.
MIRACL is one language; ShopRank is the structured preference split, as in
\Cref{tab:main_results}; Mean is over the seven ranking families; set F1
covers WikiQA and SelQA. Bold and shaded: best within a size group.}
\label{tab:jev_pool}
\end{table*}

\paragraph{Results.} On this sample, our 4B model scores higher than
Jev-1.14 on BEIR, Struct-IR, and STaRK, lower on BRIGHT, and similar on
RTEB (\Cref{tab:jev_pool}). Set F1 here covers only WikiQA and SelQA; on
all six decision targets Jev scores 69.4 against 63.3 for our 4B model
(\Cref{app:exp_decisions}). On 50 test queries per broad task, Jev scores 30.3 against 40.0 for
our 4B model on the same queries (\Cref{tab:breadth}). Because Jev's parameter count and training
data are undisclosed, these scores do not show which approach is more
efficient.

Overall, our 4B model scores higher than Jev-1.14 on the sampled
ranking mean (68.37 against 64.42), mostly through the structured
families, while Jev leads on reasoning-heavy BRIGHT and on decision
targets with many relevant candidates.

\subsection{Budget counterfactuals}
\label{app:exp_workflows}
Each of 445 pairs (77 query templates) holds the same two product texts
under two queries that differ only in the stated budget and prefer
opposite products. A pair passes only when both states are strictly
ordered correctly; no threshold is fitted. Pass rates are 88.5\% for ours
0.8B, 82.9\% for ours 4B, 60.4\% for Qwen3-Reranker-4B, 59.1\% for
Decider-4B, and 9.7\% for Qwen3-Reranker-0.6B; the 4B difference is 22.5 points ($[14.9, 30.8]$,
4,000 bootstrap resamples of query-template clusters). Labels follow the
normalized upstream budget source, which matches all 1,302 query--product
comparisons, agrees with the evaluation copy on its 853 budget-threshold
examples, and reverses its 449 control examples; the preference-split
metric in \Cref{tab:main_results} is unchanged. The test covers one
numerical constraint, not end-to-end agent success.

\appendixlimitations

\end{document}